\documentclass[11pt,a4paper]{article}

\usepackage[T1]{fontenc}
\usepackage[utf8]{inputenc}
\usepackage{lmodern}
\usepackage{microtype}
\usepackage[a4paper,left=22mm,right=22mm,top=30mm,bottom=30mm,
  headheight=40pt,headsep=19pt,footskip=30pt]{geometry}
\usepackage[table]{xcolor}
\definecolor{reportnavy}{HTML}{183451}
\definecolor{reportrule}{gray}{0.5}
\usepackage{graphicx}
\usepackage{fancyhdr}
\usepackage{titlesec}
\usepackage{amsmath,amssymb,bm}
\usepackage{booktabs,multirow,tabularx}
\usepackage{caption,subcaption}
\usepackage{algorithm}
\usepackage{algpseudocode}
\usepackage{enumitem}
\usepackage[numbers,sort&compress]{natbib}
\setcitestyle{square,comma}
\setcitestyle{citesep={,}}
\definecolor{cvprblue}{rgb}{0.21,0.49,0.74}
\usepackage[colorlinks=true,allcolors=black,citecolor=cvprblue]{hyperref}
\renewcommand{\thesection}{\arabic{section}}
\titleformat{\section}{\normalfont\fontsize{13}{16}\selectfont\bfseries\color{reportnavy}}{\thesection.}{0.55em}{}
\titleformat{\subsection}{\normalfont\normalsize\bfseries}{\thesubsection.}{0.55em}{}
\titleformat{\subsubsection}[runin]{\normalfont\normalsize\bfseries}{\thesubsubsection.}{0.55em}{}[.]
\titlespacing*{\section}{0pt}{1.05\baselineskip}{0.35\baselineskip}
\titlespacing*{\subsection}{0pt}{0.65\baselineskip}{0.20\baselineskip}
\titlespacing*{\subsubsection}{0pt}{0.65\baselineskip}{0.5em}
\setlist{nosep,leftmargin=*}

\newcommand{\PaperTitle}{LiveRefer: Towards Object-Centric Streaming Video Understanding}
\newcommand{\RunningTitle}{LiveRefer: Towards Object-Centric Streaming Video Understanding}
\newcommand{\PaperAuthors}{%
  Yizhen Jia\textsuperscript{1,3},
  Zhiyuan Qi\textsuperscript{2},
  Yue Feng\textsuperscript{1},
  Qijia Lu\textsuperscript{1},
  Zheshuo Chen\textsuperscript{1},
  Cong Pan\textsuperscript{1},
  Huazhu Fu\textsuperscript{3},
  Wentong Li\textsuperscript{1,\dag},
  Jie Qin\textsuperscript{1,\dag}}
\newcommand{\PaperAffiliations}{%
  \textsuperscript{1}Nanjing University of Aeronautics and Astronautics,
  \textsuperscript{2}Hong Kong Polytechnic University,
  \textsuperscript{3}A*STAR}
\newcommand{\PaperNotes}{%
  \textsuperscript{\dag}Corresponding authors}
\newcommand{\ProjectURL}{https://github.com/YizJia/LiveRefer.git}
\newcommand{\NUAALogoFile}{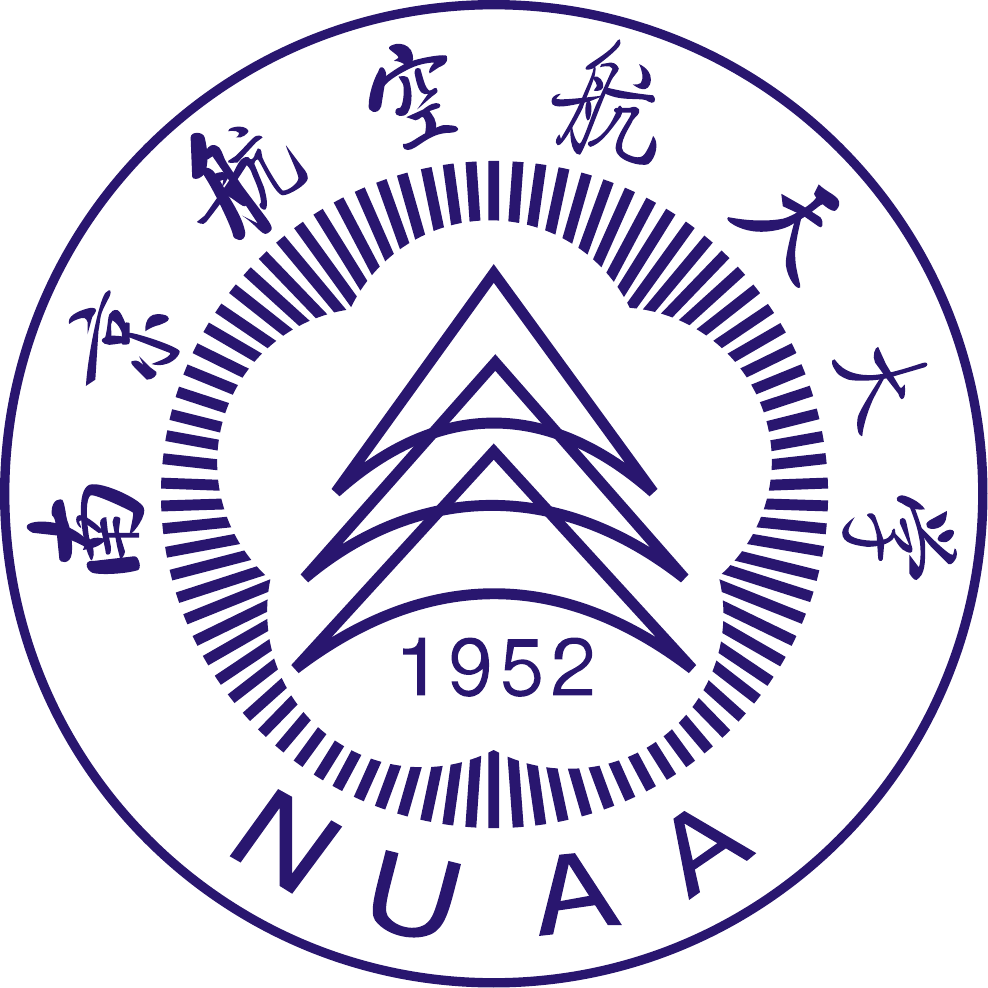}
\newcommand{\POLYULogoFile}{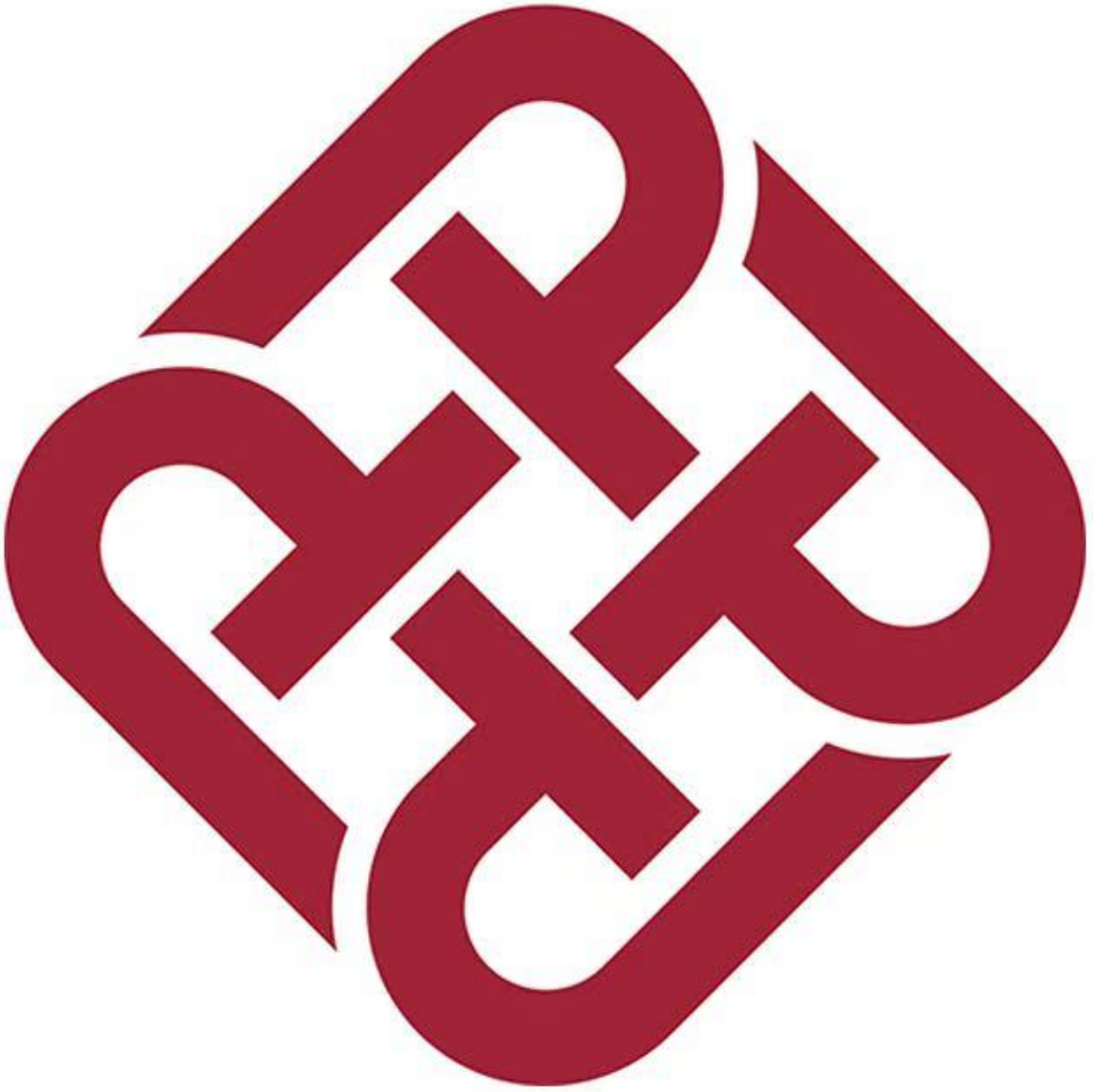}
\newcommand{\ASTARLogoFile}{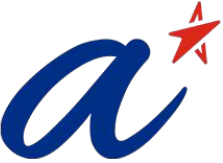}
\newcommand{\HeaderLogoHeight}{33pt}
\newcommand{\FirstPageFooter}{}

\newcommand{\HeaderEmblem}[2]{%
  \IfFileExists{#1}{\raisebox{-0.5\height}{\includegraphics[height=\HeaderLogoHeight,keepaspectratio]{#1}}}%
  {\raisebox{-0.5\height}{\sffamily\bfseries\color{reportnavy}#2}}}
\newcommand{\ReportLogoPair}{%
  \HeaderEmblem{\NUAALogoFile}{NUAA}\hspace{8pt}%
  \HeaderEmblem{\POLYULogoFile}{POLYU}\hspace{2pt}
  \HeaderEmblem{\ASTARLogoFile}{ASTAR}
  }

\fancypagestyle{firstpage}{%
  \fancyhf{}%
  \fancyhead[R]{\ReportLogoPair\rule[-\dimexpr\HeaderLogoHeight/2+3pt\relax]{0pt}{0pt}}%
  \fancyfoot[L]{\footnotesize\FirstPageFooter}%
}

\makeatletter
\renewcommand{\maketitle}{%
  \thispagestyle{firstpage}%
  \noindent{\color{reportnavy}\bfseries\fontsize{18}{22}\selectfont\PaperTitle\par}%
  \vspace{15pt}%
  \noindent{\small\bfseries\PaperAuthors\par}%
  \vspace{-5pt}%
  \noindent{\fontsize{10}{12}\selectfont\PaperAffiliations\par}%
  \vspace{-6pt}%
  \noindent{\fontsize{10}{12}\selectfont\PaperNotes\par}%
  \vspace{-2pt}%
  \noindent{\fontsize{10}{12}\selectfont\expandafter\url\expandafter{\ProjectURL}\par}%
  \vspace{19pt}%
}
\renewenvironment{abstract}{%
  \par\noindent\begingroup\fontsize{10}{13.2}\selectfont
  \setlength{\parindent}{0pt}\setlength{\parskip}{0pt}%
  \textbf{Abstract:}\par\noindent\ignorespaces
}{\par\endgroup\vspace{0.7\baselineskip}}
\makeatother
\hypersetup{pdftitle={\PaperTitle}}

\usepackage{colortbl}
\usepackage{pifont}
\newcommand{\cmark}{\ding{51}}
\newcommand{\xmark}{\ding{55}}
\newcommand{\thickhline}{\Xhline{\heavyrulewidth}}
\usepackage{makecell}
\usepackage{cuted}
\newcommand{\eg}{\emph{e.g.}}
\newcommand{\ie}{\emph{i.e.}}

\usepackage{wrapfig}
\newcolumntype{Y}{>{\centering\arraybackslash}X}
\usepackage{rotating}

\begin{document}
\maketitle

\begin{abstract}
Existing video multimodal large language models typically reason about holistic scenes and events with access to complete videos, leaving object-centric understanding under streaming video access underexplored.
We introduce \textbf{Object-Centric Streaming Video Understanding (OC-SVU)}, a task requiring models to answer questions about user-specified objects at arbitrary timestamps in a video stream.
We identify query-time instance recovery as the primary challenge of OC-SVU: a model must retain instance-discriminative evidence before it knows which object a future query will refer to, then recover the earlier appearance of that object once the query arrives.
To address this challenge, we propose \textbf{LiveRefer}, a training-free framework that decouples query-agnostic memory construction from target-conditioned evidence recovery via a Dual Memory Bank and Retrieval-Augmented Propagation.
We further introduce \textbf{LiveRefer-Bench} to evaluate understanding of object states, relations, and event descriptions through successive queries during streaming.
It contains 3,048 question-answer pairs across nine fine-grained tasks covering three temporal categories.
Experiments demonstrate that existing generalist, streaming, and object-centric models remain limited on LiveRefer-Bench, particularly for Backward Tracing.
LiveRefer-7B improves average multiple-choice accuracy by 9.27$\%$ over the corresponding streaming baseline and achieves the best overall performance among the evaluated methods.
\end{abstract}

\section{Introduction}
\label{sec:intro}

Recently, real-world applications such as robotic manipulation~\cite{liu2025aligning, chen2024vision}, embodied navigation~\cite{xin2026decovln, li2026dcsen}, and video assistance~\cite{fu2026vita} have attracted increasing attention. These applications require models to reason about the prior interactions, current state, or future evolution of objects specified by users at query time.
In such interactive scenarios, models have access only to the video stream observed up to the query timestamp, rather than the complete video.
However, existing studies~\cite{chen2024videollm, niu2025ovo, huang2025ovbench, lin2024streamingbench, wang2025videoinfer, yuan2025videorefer, zhou2026samtok, 2026qu-tg, shi2026river, wu2024longvideobench, 2026rvlm, li2024mvbench, meng2026openovideo} have explored streaming video understanding and object-centric video understanding under separate task settings, as summarized in~Table~\ref{tab:benchmark_comparison}.
Streaming video understanding methods~\cite{zhang2025flash, xia2026streamo, xie2026fluxmem, xiong2025streaming, chatterjee2025streaming, wang2025streambridge, qian2025dispider, zeng2026streamforest, yang2025svbench, wang2025omnimmi, yang2025streammem, zeng2026onestreamer, sun2026deltastreamer} primarily focus on holistic scenes, processing continuously arriving video streams and responding to queries online.
In contrast, object-centric video understanding approaches~\cite{yuan2025videorefer, yuan2025eocbench, yuan2025pixelrefer} investigate visually specified objects and are typically evaluated offline with access to complete videos.
Consequently, systematic evaluation of object-centric understanding in streaming settings remains limited, particularly when target objects are specified at query time.

\begin{figure}[t]
\centering
\includegraphics[width=0.95\linewidth]{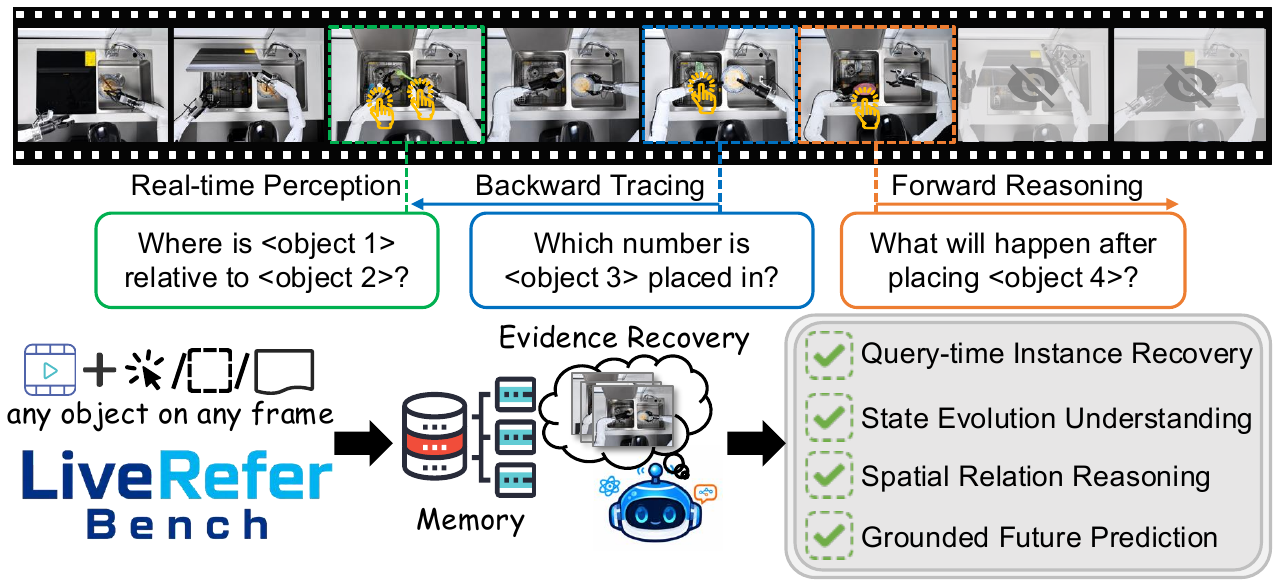}
\vspace{-1.5mm}
\caption{Overview of the OC-SVU task. Models continuously process a video stream and answer questions about objects specified through visual prompts at arbitrary query timestamps, using only the observed video frames.
}
\vspace{-2.0mm}
\label{fig:oc-svu}
\end{figure}

To bridge this gap, we introduce \textbf{Object-Centric Streaming Video Understanding} (\textbf{OC-SVU}), as illustrated in Figure~\ref{fig:oc-svu}, which requires models to reason about specified objects using only observed video content.
The central challenge of OC-SVU arises from the temporal asymmetry between reference and evidence: the object is specified only when the query arrives, after the frames that contain evidence about that object have already been processed.
The model must therefore associate the queried object with its relevant earlier appearances and recover the associated semantic states from information retained before the query.
We refer to this challenge as \textbf{query-time instance recovery}.
Addressing it requires models to retain sufficiently informative visual evidence before the object is specified and to retrieve object-specific evidence once the query is issued. A systematic evaluation of OC-SVU should therefore jointly consider query-time object specification, restricted access to the observed video stream, and temporally consistent instance association.

To address this challenge, we propose \textbf{LiveRefer}, a training-free framework that enables a vanilla offline pixel-level visual perception model to operate effectively in OC-SVU.
Since target objects are specified only through query-frame prompts, LiveRefer first constructs query-agnostic memory from observed frames and then performs target-conditioned evidence recovery.
During streaming, a Dual Memory Bank (DMB) incrementally stores observed  information in two complementary forms:
Contextual Memory maintains compact representations of the observed history, while Keyframe Memory preserves fine-grained spatial features from sparse keyframes.
Once a query arrives, Retrieval-Augmented Propagation (RAP) identifies candidate moments using scene context, reranks target-specific spatial matches, and performs local propagation of target masks.
The recovered masks are then used to construct target-conditioned video representations for reasoning about the specified object's historical trajectory, current state, and potential future evolution.

To systematically evaluate OC-SVU, we introduce \textbf{LiveRefer-Bench},
which organizes interaction queries around target instances at different timestamps, probing different aspects of object understanding as streaming observations accumulate.
LiveRefer-Bench adopts a two-tier taxonomy to assess the capabilities required by OC-SVU.
The first tier organizes tasks into Backward Tracing, Real-time Perception, and Forward Reasoning according to their temporal relation to the query timestamp.
These categories evaluate recovery from earlier frames, perception at query time, and reasoning about future outcomes, respectively.
The second tier defines nine fine-grained tasks covering object attributes and states, spatial relations, episodic and narrative memory, and predictions grounded in physical commonsense and procedural workflows.
Query timestamps, questions, and answers are constructed from spatiotemporal evidence derived from object masks and verified by human annotators.
LiveRefer-Bench contains 3,048 question-answer (QA) pairs drawn from third-person open-world videos and first-person scenarios involving daily activities, indoor navigation, and robotic manipulation.

Evaluation on LiveRefer-Bench identifies Backward Tracing as a persistent challenge, particularly in recovering historical spatial relations involving objects specified at query time. Across both model scales, LiveRefer consistently improves performance. The largest gains occur in Backward Tracing, where LiveRefer-3B and LiveRefer-7B outperform the corresponding streaming baselines by 13.45 and 12.89 percentage points, respectively. Overall, LiveRefer-7B achieves 69.40\% accuracy on multiple-choice questions and an average object narration score of 3.48, demonstrating the potential of explicit target-conditioned evidence recovery for OC-SVU.

\begin{table*}[t]
\centering
\renewcommand{\arraystretch}{0.95}
\caption{Comparison with representative video understanding benchmarks.
LiveRefer-Bench evaluates object-centric video understanding under streaming access.
MCQ, OE, Desc., and Narr. refer to multiple-choice questions, open-ended responses,
visual content descriptions, and temporal event narrations, respectively.}
\vspace{-1.5mm}
\label{tab:benchmark_comparison}
\small
\setlength{\tabcolsep}{2pt}
\begin{tabular*}{0.98\textwidth}{@{\extracolsep{\fill}}lccccccc@{}}
\thickhline
\multirow{3.5}{*}{Benchmark}
& \multicolumn{3}{c}{Task Setting}
& \multicolumn{4}{c}{Benchmark Design} \\
\cmidrule(lr){2-4}\cmidrule(lr){5-8}
& \makecell[c]{Streaming \\ Input}
& \makecell[c]{Instance-level \\ Query}
& \makecell[c]{Query-time \\ Instance Recovery}
& Ego
& Exo
& Format
& \#QA \\
\midrule
Video-MME~\cite{fu2025video}
& \xmark & \xmark & \xmark & -- & -- & MCQ & 2,700 \\
MVBench~\cite{li2024mvbench}
& \xmark & \xmark & \xmark & \cmark & \cmark & MCQ & 4,000 \\
\midrule
OVO-Bench~\cite{niu2025ovo}
& \cmark & \xmark & \xmark & \cmark & \cmark & MCQ+OE & 2,814 \\
StreamingBench~\cite{lin2024streamingbench}
& \cmark & \xmark & \xmark & -- & -- & MCQ+OE & 4,500 \\
\midrule
VideoRefer-Bench~\cite{yuan2025videorefer}
& \xmark & \cmark & \xmark & \xmark & \cmark & MCQ+Desc. & 1,400 \\
EOC-Bench~\cite{yuan2025eocbench}
& \xmark & \cmark & \xmark & \cmark & \xmark & MCQ+OE & 3,277 \\
\midrule
LiveRefer-Bench \textbf{(Ours)}
& \cmark & \cmark & \cmark & \cmark & \cmark & MCQ+Narr. & 3,048 \\
\thickhline
\end{tabular*}
\vspace{-1.0mm}
\end{table*}

Our contributions are summarized as follows:
\begin{itemize}[leftmargin=*]
    \item We introduce \textbf{Object-Centric Streaming Video Understanding (OC-SVU)}, a new task that requires models to answer questions about objects specified at query time during video streaming, and identify query-time instance recovery as its central challenge.
    \item We propose \textbf{LiveRefer}, a general training-free framework for OC-SVU that integrates query-agnostic incremental memory construction with target-conditioned retrieval and mask propagation.
    \item We construct \textbf{LiveRefer-Bench} to systematically evaluate object-centric video understanding under streaming video access. Its two-tier taxonomy comprises three temporal categories and nine fine-grained tasks across diverse egocentric and exocentric scenarios.
\end{itemize}

\section{Related Work}
\label{sec:related_work}

\subsection{Online Video Understanding}
Online video understanding requires models to incrementally process incoming frames and interact before the complete video becomes available.
VideoLLM-Online~\cite{chen2024videollm}, VideoChat-Online~\cite{huang2025ovbench}, and StreamBridge~\cite{wang2025streambridge} adapt models to streaming inputs,
while Dispider~\cite{qian2025dispider} decouples perception, decision, and generation for proactive interaction.
Flash-VStream~\cite{zhang2025flash}, Streamo~\cite{xia2026streamo}, StreamForest~\cite{zeng2026streamforest}, and other recent methods~\cite{xie2026fluxmem,shen2026simple} focus on retaining long-term context through complementary or hierarchical memory, event-level retention, and lightweight frame sampling.
Recent works~\cite{yang2025streammem, zeng2026onestreamer, sun2026deltastreamer} further develop memory construction without access to future user queries.

Evaluation has developed in parallel to cover a broader range of streaming capabilities.
StreamingBench~\cite{lin2024streamingbench}, OVO-Bench~\cite{niu2025ovo}, and OVBench~\cite{huang2025ovbench} evaluate real-time perception, memory, and contextual reasoning.
RIVER~\cite{shi2026river} additionally assesses retrospective memory across temporal intervals and proactive response timing.
SVBench~\cite{yang2025svbench} evaluates temporally grounded multi-turn dialogues, while OmniMMI~\cite{wang2025omnimmi} covers multimodal interaction in livestreams.

\subsection{Object-Centric Offline Video Understanding}
Object-centric offline video understanding uses visual prompts to specify target objects and models their appearance, motion, states, and relations within complete videos~\cite{yuan2026lmms}.
VideoRefer~\cite{yuan2025videorefer} derives fine-grained spatiotemporal object representations from region prompts, while PixelRefer~\cite{yuan2025pixelrefer} supports spatiotemporal object referring at different granularities.
RGA3~\cite{wang2025videoinfer} propagates visual prompts from one timestamp across the video for joint answer and mask prediction, while UniPixel~\cite{liu2025unipixel} integrates visual prompt understanding, segmentation, and pixel-level reasoning.
As for evaluation, VideoRefer-Bench~\cite{yuan2025videorefer} evaluates object description and diverse object-level reasoning tasks.
VideoInfer~\cite{wang2025videoinfer} focuses on instance discrimination and multi-frame temporal reasoning. EOC-Bench~\cite{yuan2025eocbench} evaluates object cognition in egocentric videos across past, present, and future settings.
Despite these advances, associating objects specified only at query time with object evidence retained from previously processed frames remains largely unexplored.

\section{LiveRefer}
\label{sec:liverefer}

\begin{figure*}[t]
\centering
\includegraphics[width=0.93\textwidth]{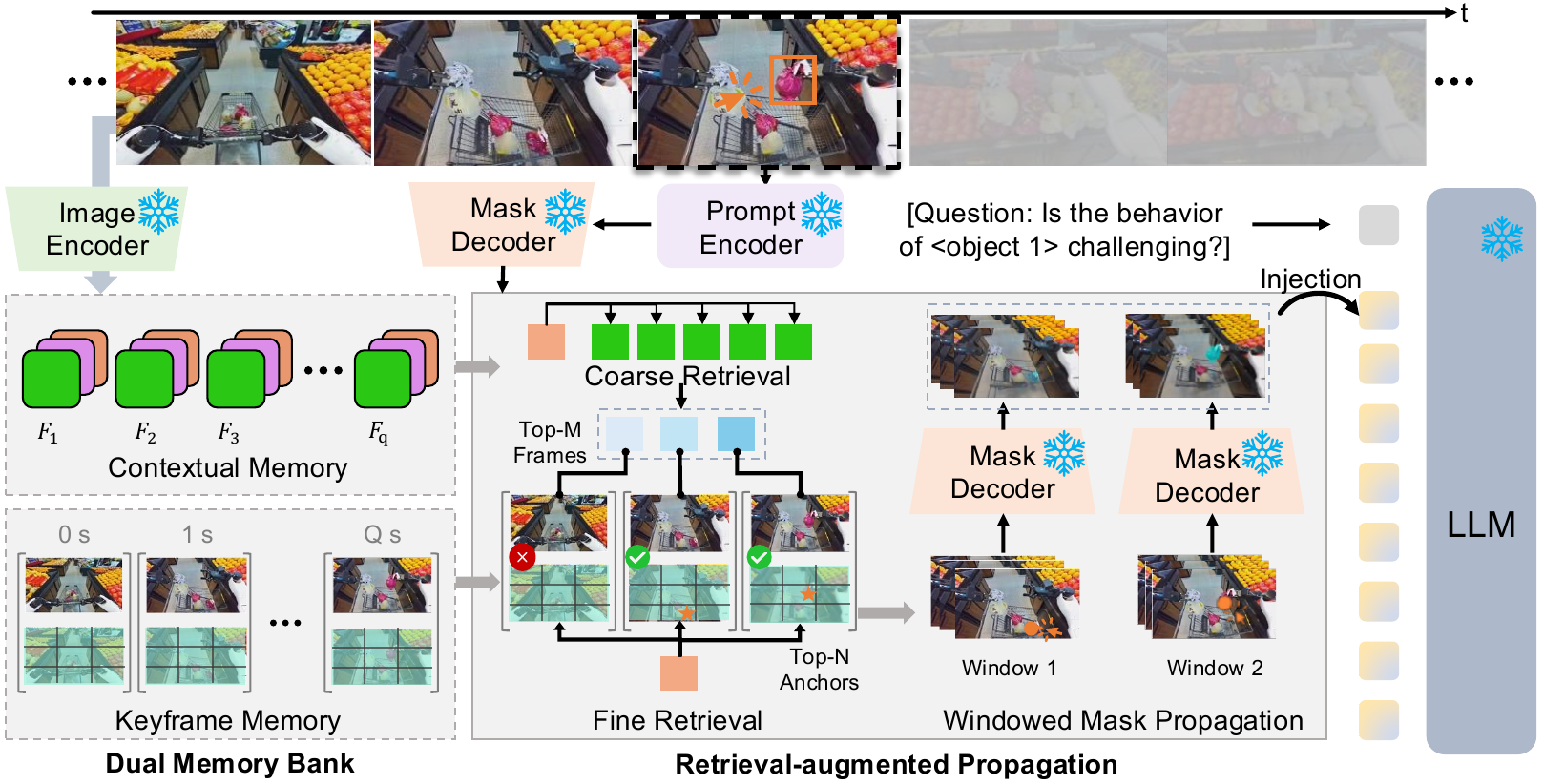}
\vspace{-1.5mm}
\caption{Overview of LiveRefer, a training-free framework for OC-SVU. As frames arrive, DMB incrementally constructs query-agnostic contextual and keyframe memories, whereas RAP performs target-conditioned retrieval and mask propagation after the query arrives.}
\vspace{-3.0mm}
\label{fig:liverefer_framework}
\end{figure*}

\subsection{Task Formulation}

Given a video $\mathcal{V}=\{v_t\}_{t=1}^{T}$, where $v_t$ denotes the frame observed at timestamp $t$, an OC-SVU model $\mathcal{M}$ processes the frames chronologically and maintains the visual context observed up to the current timestamp.
During streaming, the model may receive $N_q$ temporally ordered queries, denoted by $\mathcal{Q}$ as $\mathcal{Q} = \{\left(t_n,q_n,\mathcal{P}_{t_n}\right)\}_{n=1}^{N_q}\text{, }1 \leq t_1 \leq \cdots \leq t_{N_q} \leq T$, where $t_n$ denotes the timestamp of the $n$-th query, $q_n$ represents the corresponding natural language question, and $\mathcal{P}_{t_n}$ contains the visual prompts provided on the query frame $v_{t_n}$.
It is noted that a query may refer to either a single object or multiple objects.
The visual prompts for the $n$-th query are defined as $\mathcal{P}_{t_n} = \{ p_{t_n}^{(i)} \}_{i=1}^{N_o^{(n)}}$, where $N_o^{(n)}$ is the number of objects specified by the current query.
Each $p_{t_n}^{(i)}$ indicates the spatial location of the $i$-th object on $v_{t_n}$ in the form of a point, bounding box, or mask.

Upon receiving the $n$-th query, the model has access only to the video observed up to $t_n$, denoted by $\mathcal{V}_{\leq t_n}=\{v_t\}_{t=1}^{t_n}$.
The
answer $A_n$ is generated as $A_n = \mathcal{M}\left(\mathcal{V}_{\leq t_n}, q_n, \mathcal{P}_{t_n}\right)$.
After answering the query, $\mathcal{M}$ continues processing subsequent frames from its current streaming state.

At inference, visual prompts are provided only on the query frame, with no target locations available in earlier frames.
Consequently, answering $q_n$ requires associating the queried objects with their prior appearances and recovering their states, spatial relations, and interactions.

\subsection{Framework Overview}
We introduce \textbf{LiveRefer}, a training-free inference framework for understanding user-specified objects in streaming videos.
LiveRefer adopts an off-the-shelf, pre-trained offline pixel-level model~\cite{liu2025unipixel} as its perception and reasoning backbone.
As shown in~Figure~\ref{fig:liverefer_framework}, the model consists of a visual encoder, a prompt encoder, a mask decoder,
and an LLM.
To support the streaming input setting, we modify the original offline input format such that frames are processed chronologically, and each query is answered using only the streaming video observed up to its arrival time. This input adaptation defines the streaming baseline used in our experiments.
LiveRefer equips this streaming baseline with DMB and RAP while keeping all parameters frozen.

As each frame arrives, the visual encoder extracts frame features, which are incrementally maintained by DMB as query-agnostic streaming information.
When a query arrives, the prompt encoder and mask decoder convert each visual prompt into an initial target mask on the query frame. RAP derives a target representation from this mask and uses it to retrieve relevant earlier frames, localize matching instances, and propagate the target masks through the observed video history.
The recovered masks are then used to extract object-centric visual features from the corresponding frames. After projection, these features are injected into the input prompt for response generation by the LLM.

\subsection{Dual Memory Bank (DMB)}

The identities and number of objects involved in queries are unknown when each frame arrives.
A persistent streaming memory must therefore be query-agnostic and instance-discriminative, which retains potentially relevant visual information about queried objects that are unknown when frames arrive while remaining independent of any predefined target.
LiveRefer achieves this objective through two complementary memory components: Contextual Memory and Keyframe Memory.

Contextual Memory stores compact global representations of every processed frame. At timestamp $t$, this memory is represented as $\mathcal{G}_t=\{g_\tau\}_{\tau=1}^{t}$, where $g_\tau$ is the global visual representation of frame $v_\tau$.
These temporally indexed representations summarize overall scene evolution and enable efficient retrieval of earlier moments whose contexts are similar to that of the current query frame.

Although global representations capture broad scene semantics, they provide limited spatial detail for distinguishing individual instances.
Keyframe Memory therefore provides complementary spatial information by storing raw keyframes and their token-level visual features at fixed temporal intervals equal to twice the sampling rate in experiments.
It also retains the two-dimensional spatial index of each visual token, enabling Retrieval-Augmented Propagation (Section~\ref{sec:rap}) to perform position-aware instance matching and generate object masks on the selected keyframes.

Both memory components are updated incrementally in chronological order as the video stream progresses.
Contextual Memory provides temporally dense coverage through compact scene-level representations, whereas Keyframe Memory preserves fine-grained spatial information at a sparser set of timestamps.
The resulting DMB state is shared across successive queries, with each incoming frame extending the existing memory without requiring previously observed frames to be re-encoded.

\subsection{Retrieval-Augmented Propagation (RAP)}\label{sec:rap}

DMB records query-agnostic visual information as frames arrive, whereas object-specific evidence can be identified only after the corresponding visual prompts are provided.
RAP transforms the query-agnostic memory into target-conditioned evidence through three steps: temporal filtering, instance localization, and local propagation.
These steps jointly recover target observations that may be fragmented over time due to occlusion, temporary disappearance, viewpoint changes, or interference from visually similar instances.
When the $n$-th query arrives, RAP processes each prompt in $\mathcal{P}_{t_n}$.
For the $i$-th specified object, the visual prompt $p_{t_n}^{(i)}$ is first converted into an initial target mask $m_{t_n}^{(i)}$ on the query frame.
RAP then applies mask pooling~\cite{yuan2024osprey} to the visual encoder output to obtain the object-level query representation $z_n^{(i)}$.
This representation captures the appearance characteristics and local semantics of the region corresponding to the specified object.

RAP first reduces the temporal search space using scene-level context.
Specifically, it computes the cosine similarity between the global representation of the query frame, $g_{t_n}$, and the stored representations in Contextual Memory $\mathcal{G}_{t_n}$.
The $M$ earlier frames with the highest similarities are selected, and their temporally nearest keyframes are retrieved to form a candidate keyframe pool.
All objects specified in the same query can share the candidate pool since this filtering relies only on the global context of the query frame.
RAP subsequently performs target-specific spatial matching within the candidate keyframes.
For each object, RAP compares the query representation $z_n^{(i)}$ with token-level features at every spatial position in each candidate keyframe.
The $K$ positions with the strongest matching responses are used as point prompts for the mask decoder, which produces a set of candidate masks.
These candidate masks are further reranked based on the similarity between their pooled visual representations and $z_n^{(i)}$, and the top $N$ masks are retained as propagation anchors for object $i$.
For each retained anchor, a local temporal window storing keyframes with radius $r$ (in seconds) is defined, and the corresponding mask is propagated frame by frame within this window.
All propagation ranges are restricted to $\mathcal{V}_{\leq t_n}$.
For each object, the results from different anchors are combined at each frame to recover earlier observations from multiple candidate moments.
Applying the same procedure independently to all prompts yields the target-specific mask histories.

LiveRefer constructs target-conditioned video representations from recovered masks while preserving the association among each visual prompt, its object identifier, and the recovered observations. The language model receives these representations and $q_n$ for subsequent object-centric understanding and reasoning. By sharing query-agnostic memory across queries and recovering object-specific evidence at query time, LiveRefer supports successive object-centric queries during continuous video streaming.

\begin{figure}[t]
\centering
\includegraphics[width=0.96\textwidth]{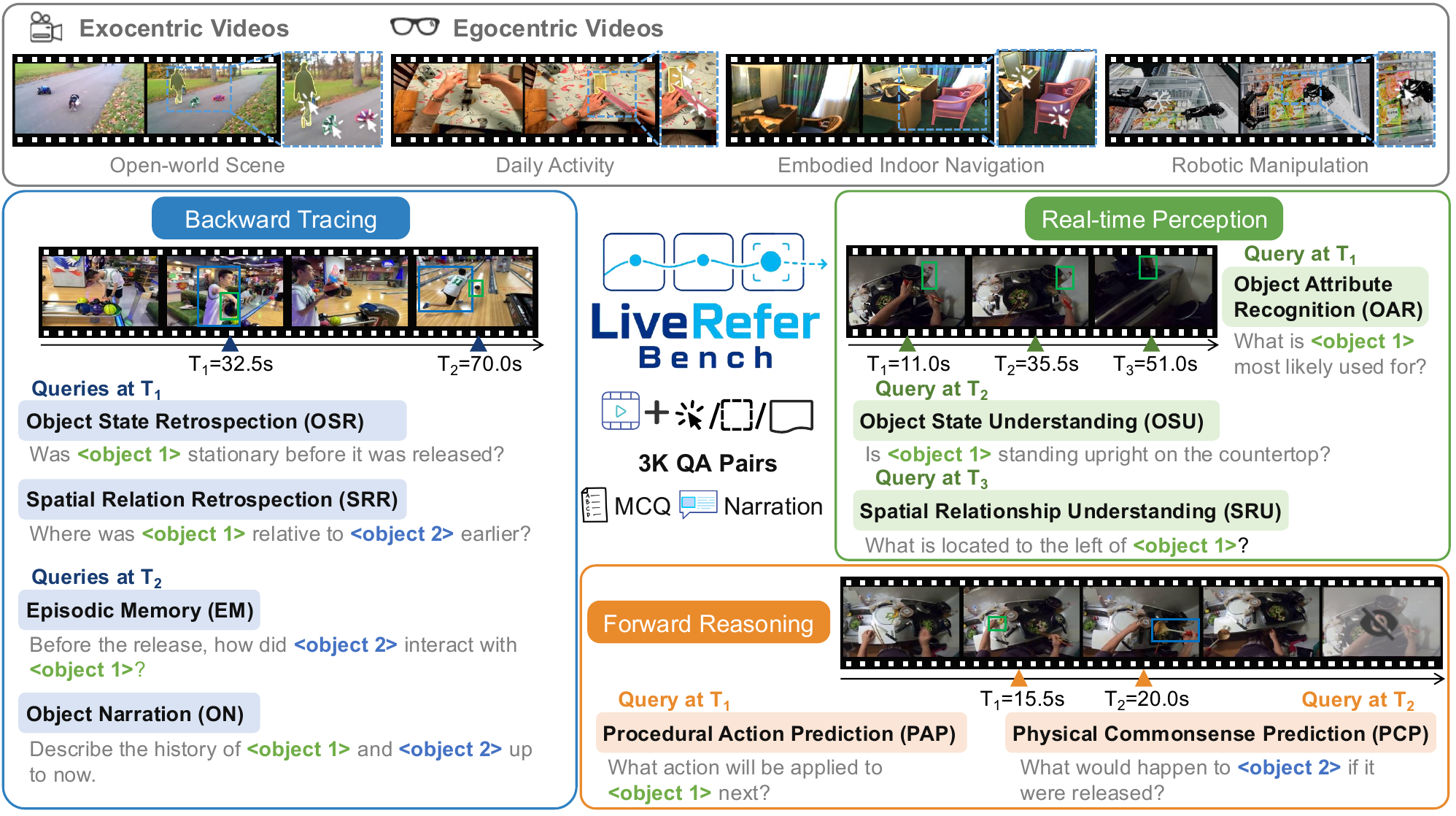}
\vspace{-1.5mm}
\caption{LiveRefer-Bench evaluates object-centric video understanding under streaming video access. It covers exocentric and egocentric videos across open-world scenes, daily activities, embodied indoor navigation, and robotic manipulation.
The evaluation follows a two-tier taxonomy comprising three temporal categories and nine fine-grained task types.
}
\vspace{-3.0mm}
\label{fig:liverefer_bench_overview}
\end{figure}

\begin{figure}[t]
  \centering
  \begin{minipage}[t]{0.48\linewidth}
    \vspace{0pt}
    \centering
    \includegraphics[width=\linewidth]{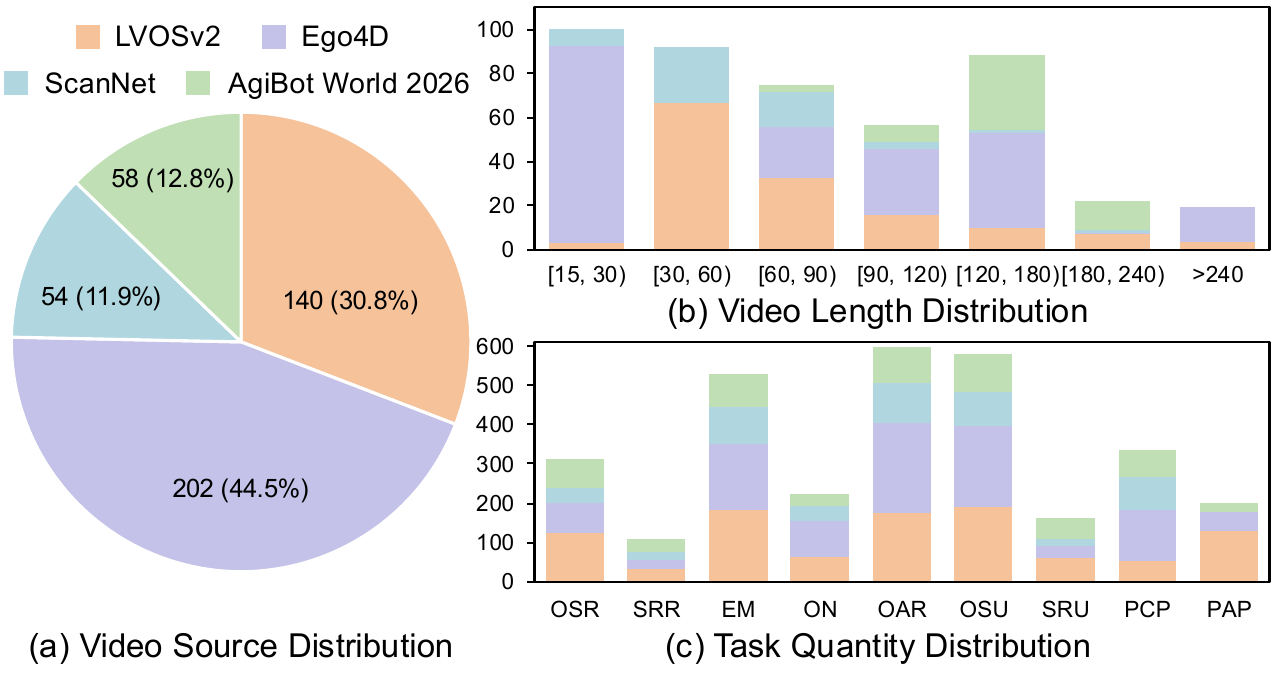}
    \captionof{figure}{Statistics of LiveRefer-Bench. (a) Distribution of videos across dataset sources. (b) Distribution of video durations by source. (c) Distribution of QA pairs by task type and source.}
    \vspace{-1.0mm}
    \label{fig:video_stats}
  \end{minipage}\hfill
  \begin{minipage}[t]{0.48\linewidth}
    \vspace{0pt}
    \centering
    \includegraphics[width=\linewidth]{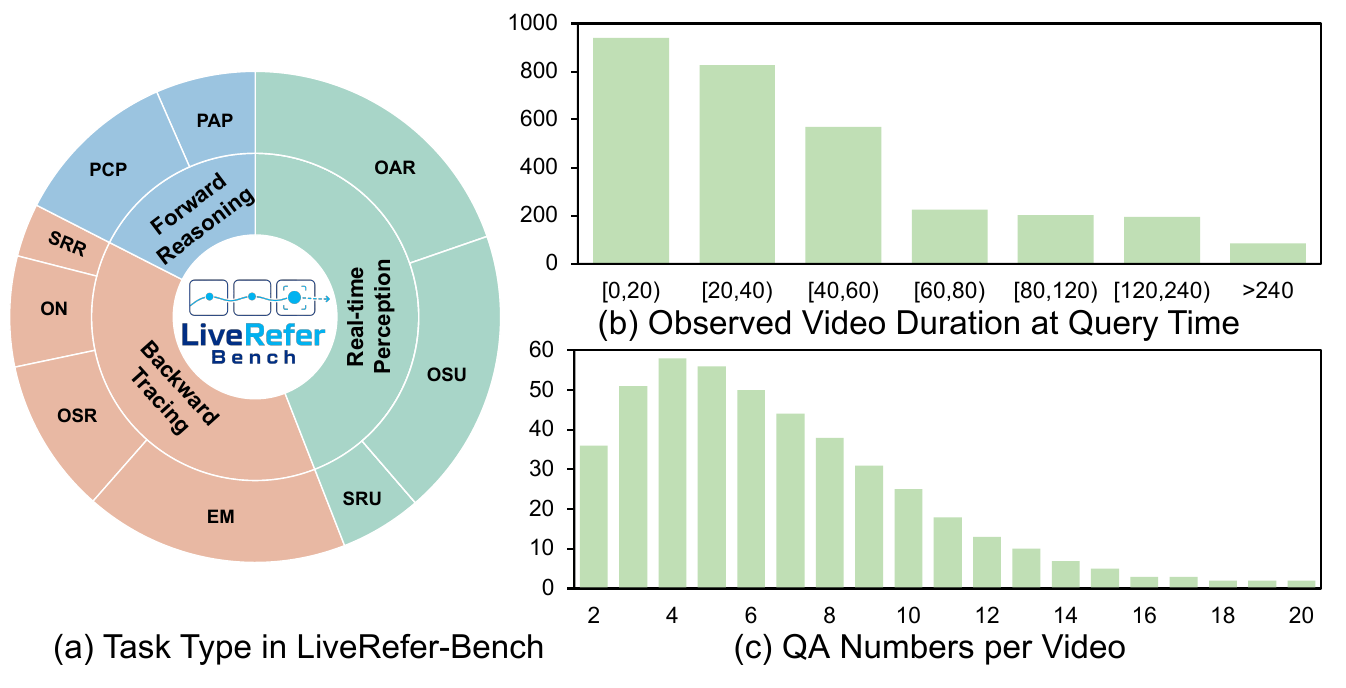}
    \captionof{figure}{Question statistics of LiveRefer-Bench. (a) Composition of the three temporal categories and nine fine-grained tasks. (b) Distribution of observed video duration at query time. (c) Distribution of QA pairs per video.}
    \vspace{-1.0mm}
    \label{fig:qa_stats}
  \end{minipage}
  \vspace{-4.0mm}
\end{figure}

\section{LiveRefer-Bench}
\label{sec:liverefer_bench}

\subsection{Taxonomy}
LiveRefer-Bench adopts a two-tier taxonomy to characterize the object-understanding capabilities required by OC-SVU (Figure~\ref{fig:liverefer_bench_overview}).  Inspired by prior benchmarks~\cite{niu2025ovo, yuan2025eocbench},
the first tier groups tasks into BT, RP, and FR according to the temporal location of target information, and the second tier comprises nine fine-grained tasks.

\subsubsection{\textbf{Backward Tracing (BT)}}
BT recovers target-specific states, spatial relations, and events by associating query-specified objects with their earlier appearance.
\textbf{Object State Retrospection (OSR)} identifies target states at an earlier timestamp or event derived from the query, or state changes bounded by that temporal anchor.
\textbf{Spatial Relation Retrospection (SRR)} determines qualitative spatial relations between the target and other objects at an earlier timestamp, or traces their temporal evolution.
\textbf{Episodic Memory (EM)} identifies actions, interactions, or events involving the target object within a specific video segment before $t_q$.
\textbf{Object Narration (ON)} chronologically summarizes relevant states, spatial relations, and events of one or more targets across the observed video.

\subsubsection{\textbf{Real-time Perception (RP)}}
RP evaluates target information at $t_q$, utilizing recent observations when necessary.
\textbf{Object Attribute Recognition (OAR)} identifies the target category and relatively stable visual or semantic attributes.
\textbf{Object State Understanding (OSU)} determines the target's instantaneous state or ongoing activities at $t_q$.
\textbf{Spatial Relationship Understanding (SRU)} determines current qualitative spatial relations between the target and other objects.

\subsubsection{\textbf{Forward Reasoning (FR)}}
FR infers future target-related outcomes immediately upon query arrival from the observed video up to $t_q$ and relevant prior knowledge.
\textbf{Physical Commonsense Prediction (PCP)} uses the target state, surrounding spatial layout, and physical commonsense to infer potential physical changes from ongoing actions, hypothetical actions, or external forces.
\textbf{Procedural Action Prediction (PAP)} predicts the next action applied to the target or its subsequent state as an observed manipulation process continues.

\subsection{Benchmark Construction}
We construct LiveRefer-Bench through a four-stage geometry-semantic synergy pipeline to ensure verifiable object-grounded QA pairs.
First, we collect videos from LVOSv2~\cite{hong2025lvos}, Ego4D~\cite{grauman2022ego4d}, ScanNet~\cite{dai2017scannet}, and AgiBot World 2026~\cite{agibotworld2026} to obtain diverse scenarios.
Second, for robust evidence grounding, we employ a Geometry-Guided Evidence strategy that uses instance masks to establish identity-consistent trajectories, then extracts semantic evidence from localized object trajectories and evidence intervals by utilizing general MLLMs, \eg, Qwen3.5-27B~\cite{qwen3.5} and Gemma 4-31B~\cite{team2026gemma}.
Third, Qwen3.5-27B~\cite{qwen3.5} takes the instantiated question templates and necessary evidence to generate a question, a reference answer, and several distracting options for each QA pair.
The resulting LiveRefer-Bench comprises multiple-choice questions (MCQs) for eight fine-grained tasks and narration questions for ON.
Fourth, the generated QA pairs undergo automatic filtering and manual validation to ensure task consistency, temporal validity, object grounding, and answer reliability.
The validated QA pairs are then assembled according to predetermined task quotas to guarantee coverage across all nine tasks.
Please refer to the \textit{Supplementary Material~Section~\ref{sec:s-liverefer-bench}} for the full pipeline and further construction details.

\subsection{Benchmark Statistics}
LiveRefer-Bench provides a multi-dimensional evaluation of OC-SVU through 3,048 QA pairs constructed from 454 videos (Figure~\ref{fig:video_stats}(a)). The videos span 15 seconds to 8 minutes, covering multiple temporal scales (Figure~\ref{fig:video_stats}(b)).
Most tasks include samples from multiple video sources, enabling task-level analysis of object-centric capabilities across temporal conditions and scene types (Figure~\ref{fig:video_stats}(c)).
Figure~\ref{fig:qa_stats} further characterizes the QA composition of the benchmark in terms of task coverage, observed video duration at query time, and the number of QA pairs per video.
The QA pairs cover BT, RP, and FR across all nine task types, supporting analysis of OC-SVU capabilities at both temporal category and task levels (Figure~\ref{fig:qa_stats}(a)).
Most queries occur within the first 60 seconds, while queries with longer observed histories are also included (Figure~\ref{fig:qa_stats}(b)). This distribution evaluates models with varying amounts of accumulated visual context available at query time.
Each video is associated with 6.7 QA pairs on average, enabling denser evaluation across the video collection (Figure~\ref{fig:qa_stats}(c)).

\begin{table}[!t]
\centering
\renewcommand{\arraystretch}{0.95}
\caption{Performance of representative MLLMs on MCQ in LiveRefer-Bench. Input denotes the number of sampled frames (f) or the streaming rate (fps).
Best and second-best results are bolded and underlined, respectively.}
\vspace{-1.5mm}
\label{tab:main}
\small
\setlength{\tabcolsep}{3pt}
\begin{tabularx}{\linewidth}{l c *{9}{Y}}
\thickhline
\multirow{2}{*}{Method} & \multirow{2}{*}{Input}
  & \multicolumn{3}{c}{BT} & \multicolumn{3}{c}{RP} & \multicolumn{2}{c}{FR}
  & \multirow{2}{*}{Avg.} \\
\cmidrule(lr){3-5}\cmidrule(lr){6-8}\cmidrule(lr){9-10}
 & & OSR & SRR & EM & OAR & OSU & SRU & PCP & PAP & \\
\hline
Random & -- & 28.44 & 20.00 & 26.38 & 25.00 & 27.29 & 23.93 & 26.44 & 25.32 & 26.05 \\
Human  & -- & 94.20 & 91.80 & 96.10 & 95.60 & 93.50 & 92.80 & 94.20 & 90.00 & 94.24\\
\hline

\rowcolor{black!5} \multicolumn{11}{c}{\textit{Proprietary Multimodal Foundation Models}} \\
\hline
GPT-6-Astra~\cite{gpt6astra}          & 32f  & 64.31 & 44.18 & 64.27 & \textbf{80.86} & 65.23 & 57.17 & \underline{68.84} & \underline{74.43} & \underline{68.08} \\
GPT-5.5~\cite{openai2025gpt55}          & 32f  & 58.42 & 27.31 & 62.18 & \underline{79.24} & 64.37 & 46.28 & 64.15 & 61.36 & 63.77 \\
Gemini-4-Neon~\cite{gemini4neon} & 32f  & 64.22 & 42.44 & \underline{64.88} & 76.34 & 65.41 & 59.42 & 66.78 & 70.80 & 66.83 \\
Gemini-3.1-Pro~\cite{gemini31pro}   & 32f  & 50.28 & 23.17 & 54.36 & 72.14 & 58.21 & 41.33 & 58.25 & 55.19 & 57.05 \\
\hline

\rowcolor{black!5} \multicolumn{11}{c}{\textit{Open-source Multimodal Foundation Models}} \\
\hline
LongVA-7B~\cite{zhang2024long}          & 32f & 28.34 & 20.16 & 33.28 & 48.17 & 41.84 & 31.26 & 39.72 & 37.31 & 38.08 \\
LongVU-7B~\cite{shen2024longvu}          & 32f & 30.27 & 20.24 & 35.31 & 49.82 & 43.18 & 32.14 & 42.27 & 38.76 & 39.76 \\
VideoLLaMA3-7B~\cite{zhang2025videollama}     & 32f & 32.18 & 20.11 & 37.34 & 53.27 & 44.86 & 33.19 & 43.82 & 41.26 & 41.84 \\
InternVL3.5-9B~\cite{wang2025internvl3}     & 32f & 43.37 & 22.41 & 48.26 & 67.18 & 55.32 & 40.24 & 53.17 & 50.28 & 52.46 \\
Qwen3.5-9B~\cite{qwen3.5}         & 32f & 41.32 & 22.27 & 46.18 & 64.83 & 53.24 & 39.31 & 52.28 & 48.76 & 50.65 \\
Gemma4-E4B~\cite{team2026gemma}         & 32f & 27.18 & 20.08 & 32.27 & 45.84 & 40.16 & 30.23 & 38.19 & 35.72 & 36.57 \\
Kimi-K3.1-Pro~\cite{team2026kimi} & 32f  & 60.12 & 28.33 & 62.08 & 77.63 & 63.28 & 46.09 & 65.29 & 62.08 & 63.58 \\
DeepSeek-V4.1-Flash~\cite{xu2026deepseek-flash} & 32f  & 45.12 & 23.21 & 52.03 & 68.29 & 56.17 & 40.24 & 55.02 & 52.71 & 54.19 \\
\hline

\rowcolor{black!5} \multicolumn{11}{c}{\textit{Streaming Video Multimodal Models}} \\
\hline
Flash-VStream-7B~\cite{zhang2025flash} & 1fps & 22.16 & 20.04 & 26.18 & 40.27 & 33.82 & 28.16 & 36.74 & 35.21 & 32.06 \\
Dispider-7B~\cite{qian2025dispider}      & 1fps & 32.29 & 20.17 & 38.24 & 54.16 & 45.82 & 34.27 & 49.21 & 44.78 & 43.36 \\
StreamForest-7B~\cite{zeng2026streamforest}  & 1fps & 37.31 & 21.26 & 44.18 & 60.82 & 50.24 & 36.19 & 52.83 & 49.27 & 48.24 \\
FluxMem-7B~\cite{xie2026fluxmem}       & 1fps & 42.36 & 22.31 & 49.24 & 67.21 & 56.18 & 39.27 & 58.32 & 52.76 & 53.44 \\
SimpleStream-8B~\cite{shen2026simple}  & 1fps & 35.24 & 20.13 & 42.31 & 58.17 & 47.82 & 35.26 & 50.78 & 47.19 & 46.12 \\
\hline

\rowcolor{black!5} \multicolumn{11}{c}{\textit{Object-centric Multimodal Models}} \\
\hline
Osprey-7B~\cite{yuan2024osprey}     & 1f  & 24.18 & 19.84 & 28.26 & 42.73 & 36.41 & 28.17 & 35.62 & 32.28 & 33.38 \\
SPHINX-V-13B~\cite{lin2025draw}  & 1f  & 26.73 & 20.11 & 30.42 & 44.16 & 38.27 & 29.84 & 37.11 & 34.26 & 35.17 \\
ViP-LLaVA-7B~\cite{cai2024vip}  & 1f  & 31.86 & 20.78 & 36.14 & 50.32 & 43.26 & 32.18 & 40.84 & 37.63 & 39.98 \\
VideoRefer-7B~\cite{yuan2025videorefer} & 16f & 40.28 & 22.17 & 46.31 & 63.24 & 53.82 & 37.26 & 47.18 & 43.76 & 49.26 \\
PixelRefer-7B~\cite{yuan2025pixelrefer} & 16f & 44.37 & 23.28 & 49.18 & 67.32 & 56.84 & 39.27 & 50.16 & 46.31 & 52.43 \\
UniPixel-3B~\cite{liu2025unipixel}   & 16f & 51.43 & 23.60 & 50.00 & 75.86 & 64.29 & 40.00 & 63.33 & 66.67 & 59.75 \\
UniPixel-7B~\cite{liu2025unipixel}   & 16f & 44.29 & 24.80 & 55.00 & 58.62 & 64.29 & 40.19 & 65.01 & 69.70 & 56.71 \\
GAR-8B~\cite{wang2025gar}   & 16f & 50.34 & 23.92 & 54.62 & 69.83 & 63.28 & 40.12 & 62.78 & 67.34 & 59.01 \\
CycleGRPO-4B~\cite{zhang2026cyclegrpo}   & 16f & 51.48 & 24.77 & 55.92 & 70.34 & \underline{66.21} & 41.33 & 66.41 & 70.94 & 60.87 \\
\hline

\rowcolor{black!5} \multicolumn{11}{c}{\textit{Object-Centric Streaming Video Multimodal Models}} \\
\hline
Baseline-3B            & 1fps & 58.57 & 20.06 & 45.00 & 65.52 & 60.71 & 43.70 & 63.47 & 63.64 & 56.55 \\
\rowcolor{blue!5} \textbf{LiveRefer-3B}             & 1fps & \underline{65.71} & \underline{44.23} & 60.00 & 75.86 & 64.29 & \underline{60.00} & 67.80 & 72.73 & 66.10 \\
Baseline-7B            & 1fps & 62.15 & 21.07 & 52.34 & 68.25 & 63.17 & 46.42 & 65.94 & 67.03 & 60.13 \\
\rowcolor{blue!5} \textbf{LiveRefer-7B}             & 1fps & \textbf{68.20} & \textbf{46.34} & \textbf{66.75} & 77.92 & \textbf{67.15} & \textbf{62.98} & \textbf{70.23} & \textbf{75.44} & \textbf{69.40} \\
\thickhline
\end{tabularx}
\vspace{-2.0mm}
\end{table}

\subsection{Evaluation Protocol and Metrics}
Following the OC-SVU formulation, each model receives question $q$ and visual prompts $\mathcal{P}_{t_q}$ on query frame $v_{t_q}$, and answers using only the observed video prefix $\mathcal{V}_{\leq t_q}$.
For MCQ samples, we report the accuracy of each fine-grained task and the overall accuracy across all MCQ samples.

Since open-ended narration admits diverse semantically equivalent expressions, exact text matching is insufficient for evaluating generated object-level narrations.
We thus employ GPT-5.5~\cite{openai2025gpt55} for reference-based semantic evaluation across five dimensions, using only the generated response and reference answer. Each dimension is scored from 0 to 5:
\textbf{\textit{i}) Target Grounding Accuracy (TGA)} evaluates whether the narration focuses on the target instance specified by the visual prompt while preserving target identity and multi-object bindings. \textbf{\textit{ii}) Temporal Scope Compliance (TSC)} assesses adherence to the temporal boundary up to $t_q$ and event chronology, ensuring no events after the query timestamp are introduced. \textbf{\textit{iii}) Event Trajectory Completeness (ETC)} measures coverage of key events and necessary developmental stages in the reference narration. \textbf{\textit{iv}) State and Relation Fidelity (SRF)} determines whether object states, spatial relations, and interactions align with the reference. \textbf{\textit{v}) Narrative Specificity and Conciseness (NSC)} assesses target-oriented specificity, relevance, and appropriate information density, penalizing redundant or irrelevant content.
Scores are averaged across narration samples for each dimension, and the average of the five dimensions gives the overall result.

\section{Experiments}
\label{sec:experiments}

\begin{table}[!t]
\centering
\caption{Performance of representative MLLMs on the ON task in LiveRefer-Bench under the LLM-Judge protocol. Input denotes the number of sampled frames (f) or the streaming rate (fps).
Best and second-best results are bolded and underlined, respectively.}
\vspace{-1.0mm}
\label{tab:on}
\small
\setlength{\tabcolsep}{3pt}
\begin{tabularx}{0.95\linewidth}{l *{7}{Y}}
\thickhline
Method & Input & TGA & TSC & ETC & SRF & NSC & Avg. \\
\hline

Human & -- & 4.66 & 4.70 & 4.65 & 4.82 & 4.79 & 4.72 \\
\hline

\rowcolor{black!5} \multicolumn{8}{c}{\textit{Proprietary Multimodal Foundation Models}} \\
\hline
GPT-6-Astra~\cite{gpt6astra}          & 32f  & 4.02 & 2.96 & 3.34 & 3.00 & 3.17 & 3.30 \\
GPT-5.5~\cite{openai2025gpt55}          & 32f  & 3.46 & 2.81 & 2.94 & 2.57 & 2.96 & 2.95 \\
Gemini-4-Neon~\cite{gemini4neon} & 32f  & \underline{4.08} & 2.98 & 3.39 & 2.85 & \underline{3.27} & 3.31 \\
Gemini-3.1-Pro~\cite{gemini31pro}   & 32f  & 3.10 & 2.46 & 2.53 & 2.29 & 2.65 & 2.61 \\
\hline

\rowcolor{black!5} \multicolumn{8}{c}{\textit{Open-source Multimodal Foundation Models}} \\
\hline
LongVA-7B~\cite{zhang2024long}          & 32f & 2.18 & 1.56 & 1.83 & 1.42 & 1.96 & 1.79 \\
LongVU-7B~\cite{shen2024longvu}          & 32f & 2.29 & 1.63 & 1.91 & 1.50 & 2.04 & 1.87 \\
VideoLLaMA3-7B~\cite{zhang2025videollama}     & 32f & 2.44 & 1.77 & 2.02 & 1.68 & 2.16 & 2.01 \\
InternVL3.5-9B~\cite{wang2025internvl3}     & 32f & 3.08 & 2.34 & 2.56 & 2.19 & 2.69 & 2.57 \\
Qwen3.5-9B~\cite{qwen3.5}         & 32f & 2.97 & 2.23 & 2.47 & 2.11 & 2.61 & 2.48 \\
Gemma4-E4B~\cite{team2026gemma}         & 32f & 2.10 & 1.49 & 1.74 & 1.36 & 1.91 & 1.72 \\
Kimi-K3.1-Pro~\cite{team2026kimi} & 32f  & 3.52 & 3.07 & 3.11 & \textbf{3.08} & 3.17 & 3.19 \\
DeepSeek-V4.1-Flash~\cite{xu2026deepseek-flash} & 32f  & 2.91 & 2.40 & 2.39 & 2.22 & 2.51 & 2.49 \\
\hline

\rowcolor{black!5} \multicolumn{8}{c}{\textit{Streaming Video Multimodal Models}} \\
\hline
Flash-VStream-7B~\cite{zhang2025flash} & 1fps & 1.94 & 1.42 & 1.56 & 1.31 & 1.83 & 1.61 \\
Dispider-7B~\cite{qian2025dispider}      & 1fps & 2.48 & 1.81 & 2.05 & 1.73 & 2.22 & 2.06 \\
StreamForest-7B~\cite{zeng2026streamforest}  & 1fps & 2.86 & 2.13 & 2.38 & 2.04 & 2.53 & 2.39 \\
FluxMem-7B~\cite{xie2026fluxmem}       & 1fps & 3.07 & 2.36 & 2.63 & 2.21 & 2.71 & 2.60 \\
SimpleStream-8B~\cite{shen2026simple}  & 1fps & 2.71 & 2.00 & 2.23 & 1.91 & 2.39 & 2.25 \\
\hline

\rowcolor{black!5} \multicolumn{8}{c}{\textit{Object-centric Multimodal Models}} \\
\hline
DAM-8B~\cite{lian2025dam}        & 16f & 3.60 & 2.68 & 2.85 & 2.49 & 2.93 & 2.91 \\
PAM-3B~\cite{lin2025pam}        & 16f & 3.05 & 2.12 & 2.34 & 1.98 & 2.51 & 2.40 \\
PixelRefer-7B~\cite{yuan2025pixelrefer} & 16f & 3.62 & 2.71 & 2.86 & 2.48 & 2.92 & 2.92 \\
UniPixel-3B~\cite{liu2025unipixel}   & 16f & 3.18 & 2.32 & 2.41 & 2.06 & 2.54 & 2.50 \\
UniPixel-7B~\cite{liu2025unipixel}   & 16f & 3.24 & 2.39 & 2.48 & 2.11 & 2.60 & 2.56 \\
GAR-8B~\cite{wang2025gar}   & 16f & 3.53 & 2.70 & 2.96 & 2.65 & 3.07 & 2.98 \\
CycleGRPO-4B~\cite{zhang2026cyclegrpo}   & 16f & 3.62 & 2.72 & 3.07 & 2.72 & 3.11 & 3.05  \\
\hline

\rowcolor{black!5} \multicolumn{8}{c}{\textit{Object-Centric Streaming Video Multimodal Models}} \\
\hline
Baseline-3B          & 1fps & 2.94 & 2.18 & 2.21 & 1.96 & 2.41 & 2.34 \\
\rowcolor{blue!5} \textbf{LiveRefer-3B}           & 1fps & 4.06 & \underline{3.08} & \underline{3.44} & 2.88 & 3.22 & \underline{3.34} \\
Baseline-7B          & 1fps & 3.08 & 2.26 & 2.34 & 2.04 & 2.52 & 2.45 \\
\rowcolor{blue!5} \textbf{LiveRefer-7B}           & 1fps & \textbf{4.22} & \textbf{3.21} & \textbf{3.58} & \underline{3.01} & \textbf{3.36} & \textbf{3.48} \\
\thickhline
\end{tabularx}
\vspace{-3.0mm}
\end{table}

\subsection{Experimental Setup}

Based on LiveRefer-Bench, we compare LiveRefer with four types of MLLMs:
\textit{i) Proprietary MLLMs}, including GPT-6-Astra~\cite{gpt6astra}, GPT-5.5~\cite{openai2025gpt55}, Gemini-4-Neon~\cite{gemini4neon}, and Gemini-3.1-Pro~\cite{gemini31pro}.
\textit{ii) Open-source generalist MLLMs}, including LongVA-7B~\cite{zhang2024long}, LongVU-7B~\cite{shen2024longvu}, VideoLLaMA3-7B~\cite{zhang2025videollama}, InternVL3.5-9B~\cite{wang2025internvl3}, Qwen3.5-9B~\cite{qwen3.5}, Gemma4-E4B~\cite{team2026gemma}, Kimi-K3.1-Pro~\cite{team2026kimi}, and DeepSeek-V4.1-Flash~\cite{xu2026deepseek-flash}.
\textit{iii) Streaming Video MLLMs}, including Flash-VStream-7B~\cite{zhang2025flash}, Dispider-7B~\cite{qian2025dispider}, StreamForest-7B~\cite{zeng2026streamforest}, FluxMem-7B~\cite{xie2026fluxmem}, and SimpleStream-8B~\cite{shen2026simple}.
\textit{iv) Object-centric MLLMs}, including Osprey-7B~\cite{yuan2024osprey}, SPHINX-V-13B~\cite{lin2025draw}, ViP-LLaVA-7B~\cite{cai2024vip}, VideoRefer-7B~\cite{yuan2025videorefer}, PixelRefer-7B~\cite{yuan2025pixelrefer}, DAM-8B~\cite{lian2025dam}, PAM-3B~\cite{lin2025pam}, UniPixel-3B~\cite{liu2025unipixel}, UniPixel-7B~\cite{liu2025unipixel}, GAR-8B~\cite{wang2025gar}, and CycleGRPO-4B~\cite{zhang2026cyclegrpo}.

All models are evaluated under zero-shot settings using default implementations. Among these models, offline models are evaluated independently on videos truncated at each query timestamp, whereas streaming models process frames chronologically and retain streaming state across queries. For models without a native region-level prompt interface, the visual prompt is rendered on the query frame following prior works~\cite{yuan2024osprey, yuan2025eocbench}.
For our LiveRefer, we empirically set $M, K, N, r$ to 10, 5, 3, 5s, respectively, in all experiments to balance retrieval coverage across earlier frames, target localization reliability, and inference efficiency. All experiments are conducted on a single NVIDIA A100 GPU, equipped with 40 GB device memory.

\subsection{Main Results}

Table~\ref{tab:main} and~Table~\ref{tab:on} compare representative MLLMs on LiveRefer-Bench under streaming video access.
Random guessing provides a reference performance for MCQ samples, and three human volunteers answer both MCQ and narration questions. Additional comparison results and efficiency analysis are provided in the \textit{Supplementary Material~Section~\ref{sec:s-experiments}}.

\noindent{\bf Multiple-choice questions.}
As shown in Table~\ref{tab:main}, LiveRefer-3B and LiveRefer-7B outperform the corresponding streaming baselines by 9.55 and 9.27 percentage points, respectively, with the same 1 fps input. Both model scales exhibit similar improvement patterns, with the largest gains occurring in SRR (+24.17\% and +25.27\%, respectively), followed by SRU and EM. These improvements are consistent with the design of LiveRefer, which preserves instance-discriminative information during streaming and recovers target-specific evidence upon query arrival.
LiveRefer-7B achieves an overall accuracy of 69.40\% and is competitive with proprietary MLLMs, surpassing both GPT-6-Astra~\cite{gpt6astra} and Gemini-4-Neon~\cite{gemini4neon} across all three Backward Tracing MCQ tasks.

\noindent{\bf Object narration questions.}
Relative to the corresponding streaming baselines, LiveRefer-3B and LiveRefer-7B improve the average narration score by 1.00 and 1.03 points, respectively (Table~\ref{tab:on}). Both models obtain the largest gains in ETC, followed by TGA, which indicates more complete coverage of object-related events and better preservation of target identity throughout the narration. Notably, even LiveRefer-3B achieves higher TSC and ETC scores than the proprietary models, suggesting that explicit recovery of object-specific historical evidence helps maintain temporal consistency and event coverage.

\begin{table}[t]
\centering
\caption{Ablation study of DMB and RAP on the MCQ task in LiveRefer-Bench. All variants use LiveRefer-3B.
\xmark~denotes replacement with a simpler alternative, \ie, a FIFO buffer retaining the 16 most recently observed frames for DMB, or retrieval of the top-10 frames followed by direct target mask prediction for RAP.
}
\vspace{-1.0mm}
\label{tab:ablation_memory}
\small
\begin{tabularx}{0.98\linewidth}{YY YYY YYY YY Y}
\thickhline
\multicolumn{2}{c}{Modules}
  & \multicolumn{3}{c}{BT}
  & \multicolumn{3}{c}{RP}
  & \multicolumn{2}{c}{FR}
  & \multirow{2}{*}{Avg.} \\
\cmidrule(lr){1-2}\cmidrule(lr){3-5}\cmidrule(lr){6-8}\cmidrule(lr){9-10}
DMB & RAP & OSR & SRR & EM & OAR & OSU & SRU & PCP & PAP & \\
\midrule
\xmark & \xmark & 58.57 & 20.06 & 45.00 & 65.52 & 60.71 & 43.70 & 63.47 & 63.64 & 56.55 \\
\cmark & \xmark & 61.43 & 30.77 & 52.00 & 71.72 & 62.50 & 57.38 & 65.37 & 68.18 & 61.61 \\
\xmark & \cmark & 60.00 & 28.85 & 48.00 & 69.66 & 61.61 & 53.28 & 64.15 & 66.23 & 59.49 \\
\rowcolor{blue!5} \cmark & \cmark & \textbf{65.71} & \textbf{44.23} & \textbf{60.00} & \textbf{75.86} & \textbf{64.29} & \textbf{60.00} & \textbf{67.80} & \textbf{72.73} & \textbf{66.10} \\
\thickhline
\end{tabularx}
\vspace{-2.0mm}
\end{table}

\begin{table}[t]
\centering
\caption{Ablation study of DMB and RAP on the ON task in LiveRefer-Bench. All variants use LiveRefer-3B.
\xmark~denotes the same FIFO buffer and top-10 mask prediction alternatives as in the MCQ ablation.
}
\vspace{-1.0mm}
\label{tab:ablation_on}
\small
\begin{tabularx}{0.98\textwidth}{YY YYYYY Y}
\thickhline
\multicolumn{2}{c}{Modules} & \multirow{2}{*}{TGA} & \multirow{2}{*}{TSC} & \multirow{2}{*}{ETC} & \multirow{2}{*}{SRF} & \multirow{2}{*}{NSC} & \multirow{2}{*}{Avg.} \\
\cmidrule(lr){1-2}
DMB & RAP & & & & & &  \\
\midrule
\xmark & \xmark & 2.94 & 2.18 & 2.21 & 1.96 & 2.41 & 2.34 \\
\cmark & \xmark & 3.58 & 2.73 & 2.96 & 2.41 & 2.87 & 2.91 \\
\xmark & \cmark & 3.34 & 2.51 & 2.71 & 2.29 & 2.68 & 2.71 \\
\rowcolor{blue!5} \cmark & \cmark & \textbf{4.06} & \textbf{3.08} & \textbf{3.44} & \textbf{2.88} & \textbf{3.22} & \textbf{3.34} \\
\thickhline
\end{tabularx}
\vspace{-2.0mm}
\end{table}

\subsection{Ablation Study}
\label{sec:ablation}

We ablate the key components and design choices of LiveRefer on LiveRefer-Bench.

\begin{wraptable}{r}{0.48\linewidth}
  \vspace{-14pt}
    \centering
    \caption{Effect of visual prompt type on LiveRefer performance in LiveRefer-Bench MCQ.
    }
    \vspace{-1.5mm}
    \label{tab:ablation_prompt}
    \small
    \setlength{\tabcolsep}{3pt}
    \begin{tabularx}{\linewidth}{l *{4}{Y}}
    \thickhline
    Method
    & BT
    & RP
    & FR
    & Avg. \\
    \hline

    \rowcolor{black!5} \multicolumn{5}{c}{\textit{Point Prompt}} \\
    \hline
    Baseline-3B & 45.68 & 59.53 & 63.29 & 55.58 \\
    \textbf{LiveRefer-3B} & 59.11 & 68.21 & 69.12 & 65.32 \\
    \hline

    \rowcolor{black!5} \multicolumn{5}{c}{\textit{Box Prompt}} \\
    \hline
    Baseline-3B & 46.65 & 60.78 & 63.53 & 56.55 \\
    \textbf{LiveRefer-3B} & 60.10 & 68.94 & 69.65 & 66.10 \\
    \hline

    \rowcolor{black!5} \multicolumn{5}{c}{\textit{Mask Prompt}} \\
    \hline
    Baseline-3B & 47.04 & 61.79 & 63.64 & 57.18 \\
    \textbf{LiveRefer-3B} & \textbf{60.47} & \textbf{69.55} & \textbf{70.40} & \textbf{66.66} \\
    \thickhline
    \end{tabularx}
  \vspace{-6pt}
\end{wraptable}
\noindent{\bf Component-wise analysis.}
~Table~\ref{tab:ablation_memory} and~Table~\ref{tab:ablation_on} show that DMB and RAP independently improve both MCQ and narration performance.
Combining both modules increases the MCQ average from $56.55\%$ to $66.10\%$ and the narration average from $2.34$ to $3.34$.
The combination particularly improves SRR and SRU for MCQ and TGA and ETC for narration. These results support the complementary roles of DMB in retaining query-agnostic history and RAP in recovering target-conditioned evidence for instance association.

\noindent{\bf Visual prompt type.}
Across point, box, and mask prompts, LiveRefer consistently outperforms the corresponding baselines in all three temporal categories, achieving average accuracy gains of at least 9.48\% (Table~\ref{tab:ablation_prompt}). Notably, the improvement on BT exceeds 13.4\% under every prompt type, and LiveRefer-3B using sparse point prompts (65.32\%) substantially surpasses Baseline-3B even when the latter receives dense mask prompts (57.18\%). Although finer spatial prompts yield modest monotonic gains from 65.32\% to 66.66\% by producing cleaner initial target masks for feature pooling, the narrow 1.34\% variation across prompt granularities demonstrates the effectiveness of unifying diverse prompts into query-frame masks prior to RAP. This stability is particularly advantageous in interactive streaming scenarios, where users typically specify target objects via lightweight clicks or bounding boxes.

\begin{figure}[t]
\centering
\includegraphics[width=0.98\textwidth]{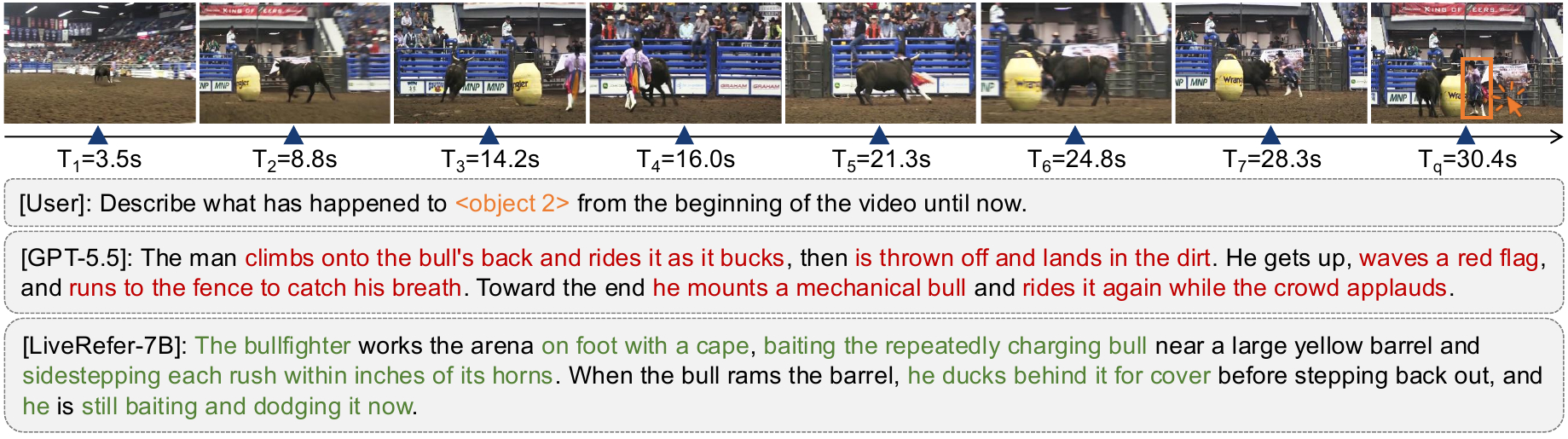}
\vspace{-1.5mm}
\caption{Qualitative comparison between GPT-5.5~\cite{openai2025gpt55} and LiveRefer-7B on the Object Narration task in LiveRefer-Bench. Red text highlights incorrect or unsupported content, while green text indicates correctly recovered object-centric events and trajectories.}
\vspace{-3.0mm}
\label{fig:qualitative_on}
\end{figure}

\subsection{Qualitative Analysis}

Figure~\ref{fig:qualitative_on} compares the narration generated by GPT-5.5~\cite{openai2025gpt55} and LiveRefer-7B for one sample.
GPT-5.5~\cite{openai2025gpt55} introduces unsupported actions, whereas LiveRefer-7B recovers the observed interaction between the prompted person and the bull.
This example shows that LiveRefer-7B better preserves target identity and event trajectories while avoiding unsupported content, consistent with improvements on TGA and ETC.

\section{Conclusion}
This work introduces OC-SVU for understanding and reasoning about objects specified at query time in streaming videos.
We propose LiveRefer, a training-free framework combining query-agnostic visual memory construction with target-conditioned evidence recovery. We further introduce LiveRefer-Bench for systematic evaluation.
Experiments reveal the difficulty of Backward Tracing, particularly in recovering historical object relations and event trajectories.
LiveRefer consistently improves both multiple-choice accuracy and object narration scores across two model scales, achieving particularly pronounced gains in Backward Tracing.
These findings highlight the importance of preserving instance-discriminative evidence before target specification and recovering it upon query arrival.

\bibliographystyle{unsrtnat}
\bibliography{references}

\clearpage
\appendix

\begingroup
  \color{reportnavy}\bfseries\fontsize{18}{22}\selectfont
  \noindent Supplementary Material\par
\endgroup
\vspace{12pt}

\renewcommand{\thefigure}{S.\arabic{figure}}
\renewcommand{\thetable}{S.\arabic{table}}
\renewcommand{\theequation}{S.\arabic{equation}}

\setcounter{figure}{0}
\setcounter{table}{0}
\setcounter{equation}{0}

\begin{figure}[H]
    \centering
    \includegraphics[width=0.98\linewidth]{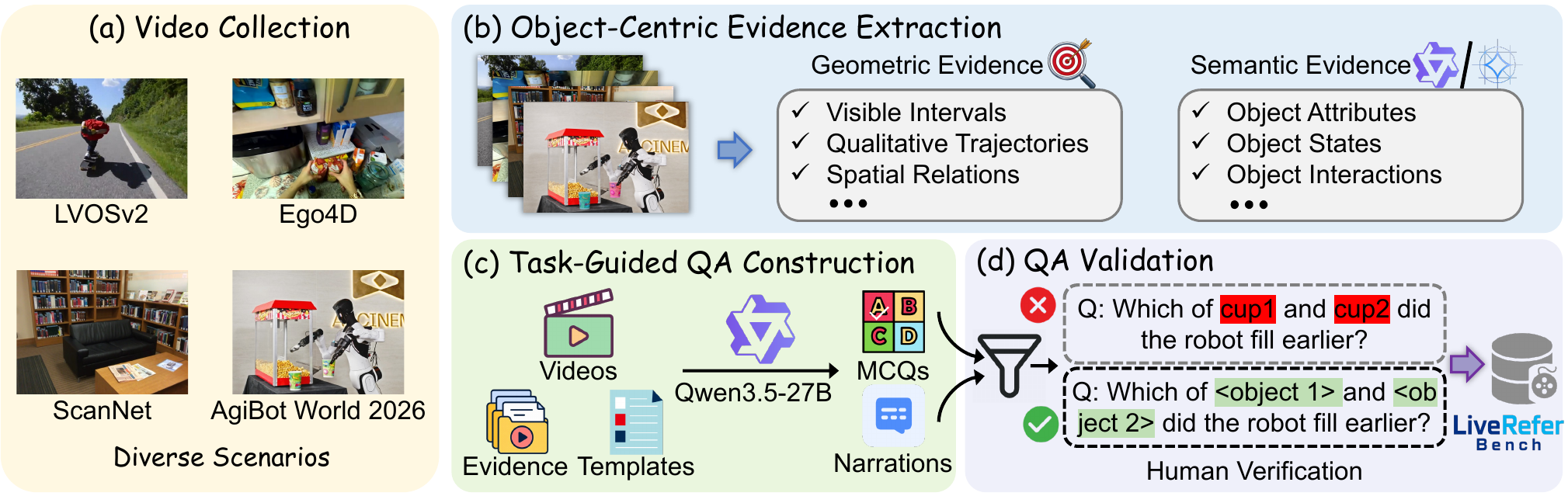}
    \vspace{-1.5mm}
    \captionof{figure}{
     Construction pipeline of LiveRefer-Bench. The pipeline comprises four stages: video collection, object-centric evidence extraction, task-guided QA construction, and QA validation.
    }
    \vspace{-3.0mm}
    \label{fig:benchmark_construction}
\end{figure}

This supplementary material complements the main paper with further details on the construction of LiveRefer-Bench and additional experimental analyses.  We first describe the four-stage construction pipeline of LiveRefer-Bench (Section~\ref{sec:s-liverefer-bench}). Then, we present computational efficiency and ablation studies, qualitative examples, and evaluations on VideoRefer-Bench~\cite{yuan2025videorefer} and EOC-Bench~\cite{yuan2025eocbench}, which assess the applicability of LiveRefer to object-centric offline video understanding (Section~\ref{sec:s-experiments}).

\section{More Benchmark Construction Details of LiveRefer-Bench}
\label{sec:s-liverefer-bench}

Figure~\ref{fig:benchmark_construction} summarizes the four-stage construction pipeline of LiveRefer-Bench, comprising video collection, object-centric evidence extraction, task-guided QA construction, and QA validation. We further detail the annotation procedures, including evidence extraction, timestamp selection, template curation, QA generation, and validation.

\noindent{\bf Video collection.}
LiveRefer-Bench is constructed from four publicly available datasets, LVOSv2~\cite{hong2025lvos}, Ego4D~\cite{grauman2022ego4d}, ScanNet~\cite{dai2017scannet}, and AgiBot World 2026~\cite{agibotworld2026}, covering complementary scenarios, including third-person open-world scenes~\cite{hong2025lvos}, first-person daily activities~\cite{grauman2022ego4d}, indoor embodied navigation~\cite{dai2017scannet}, and robotic manipulation~\cite{agibotworld2026}.
These videos collectively cover long-term identity recovery, evolving states and interactions, spatial understanding under moving viewpoints, and state changes during manipulation.

\noindent{\bf Object-centric evidence extraction.}
Following the Geometry-Guided Evidence strategy in the main paper, we first construct geometric evidence from instance masks, establishing identity-consistent trajectories and temporal anchors.
For LVOSv2~\cite{hong2025lvos} and Ego4D~\cite{grauman2022ego4d}, we use the original instance masks and EgoMask~\cite{liang2025egomask} annotations, respectively. ScanNet~\cite{dai2017scannet} masks are converted from released annotations, and AgiBot World 2026~\cite{agibotworld2026} masks are manually annotated.
Unified instance identities yield cross-frame trajectories containing visibility intervals, qualitative trajectories accounting for camera motion, and inter-object spatial relationships.
These fields locate candidate changes and guide task-specific selection of evidence intervals and query timestamps.
BT timestamps follow relevant historical evidence, while RP timestamps permit determination of current attributes, states, or relations using recent context.
FR timestamps precede target outcomes or occur while the corresponding processes remain incomplete.
Each target is visible at its query timestamp, enabling the visual prompt to identify the target in the query frame. Full videos are used during offline annotation to verify object trajectories, evidence intervals, and query timestamps.

Semantic evidence complements geometric evidence with object attributes, states, actions, and interactions.
To mitigate potential hallucinations from a single model, we employ Qwen3.5-27B~\cite{qwen3.5} and Gemma 4-31B~\cite{team2026gemma} to independently generate semantic annotations using identical prompts and visual inputs, which include target object crops, mask-prompted frames, local scene context, and clips from the corresponding evidence intervals.
The output of Qwen3.5-27B~\cite{qwen3.5} serves as the primary semantic evidence, while DeepSeek-V4-Pro~\cite{xu2026deepseek} compares the outputs of both models and assigns agreement-based confidence levels, with lower confidence assigned to cases exhibiting greater semantic discrepancies.
Each evidence record stores the target object, query timestamp, evidence interval, geometric evidence, semantic evidence, and confidence level.

\noindent{\bf Task-guided QA construction.}
Using these records, we build a task template bank that translates the taxonomy into explicit evidence and generation constraints.
Each template corresponds to one fine-grained task and temporal category and specifies the required object, temporal, geometric, and semantic fields.
We collect candidate templates from existing video understanding benchmarks~\cite{niu2025ovo,huang2025ovbench,yuan2025videorefer,yuan2025eocbench}, filter and standardize them, and map them to the taxonomy.
Moreover, custom templates are utilized to supplement tasks with insufficient coverage.
The agreement-based confidence levels guide semantic evidence screening before template instantiation.

Qwen3.5-27B~\cite{qwen3.5} receives the instantiated template, evidence record, and visual context to generate a question and reference answer. For MCQs, it additionally generates distractors.
This process requires each question to refer explicitly to the visually prompted target object and follow the specified temporal constraints.
Reference answers are supported by object evidence within the task-specific temporal scope.
BT and RP reference answers use only evidence available at or before $t_q$.
For observed-outcome FR samples, events after $t_q$ are consulted only during offline annotation to construct and verify reference answers.

\noindent{\bf QA validation.}
The generated QA pairs first undergo automatic filtering based on structured rules and DeepSeek-V4-Pro~\cite{xu2026deepseek} to identify incomplete, duplicated, malformed, unsupported, or ambiguous samples.
A team of five trained annotators then reviews the remaining candidates against the source videos, query timestamps, and visual prompts.
The review assesses task consistency, object grounding, temporal validity, and answer correctness, including the uniqueness of the correct option for MCQ samples.
Cases involving uncertain or conflicting judgments are adjudicated through annotator voting.
Correctable samples are revised and re-verified, whereas those with insufficient evidence or unresolved ambiguity are discarded.
The validated QA pairs are subsequently assembled according to predetermined task quotas to ensure coverage across all nine tasks.

\begin{table}[t]
\centering
\caption{Query-time computational cost on LiveRefer-Bench.
The comparison includes general-purpose MLLMs, streaming video understanding models, object-centric video understanding models, and the corresponding baseline.
Token consumption denotes the average number of input tokens per query, while TTFT measures the time from query arrival to the first generated token, excluding asynchronous memory construction.
All methods are evaluated on a single NVIDIA A100 GPU.}
\vspace{-1.5mm}
\label{tab:efficiency}
\small
\begin{tabularx}{0.6\linewidth}{lYY}
\toprule
Model        & Token Consumption & TTFT (s) \\
\midrule
Qwen3.5-9B~\cite{qwen3.5}   & 17,585            & 4.10              \\
Dispider-7B~\cite{qian2025dispider}  & 2,309             & 2.65              \\
UniPixel-7B~\cite{liu2025unipixel}  & 4,156             & 2.30              \\
Baseline-7B  & 7,643             & 2.85              \\
LiveRefer-7B & 7,563             &    3.03           \\
\bottomrule
\end{tabularx}
\vspace{-1.0mm}
\end{table}

\section{Additional Experiments}
\label{sec:s-experiments}

\subsection{Efficiency and Ablation Analysis}

\noindent{\bf Computational efficiency.}
As shown in Table~\ref{tab:efficiency}, LiveRefer-7B maintains token consumption comparable to that of Baseline-7B (7,563 vs. 7,643), with TTFT increasing only from 2.85 to 3.03 seconds.
These results, together with the MCQ and narration performance reported in Tables~2 and~3 of the main paper, illustrate the trade-off between query-time computational cost and object-centric understanding capability.
Although Dispider-7B~\cite{qian2025dispider} and UniPixel-7B~\cite{liu2025unipixel} incur lower computational costs, LiveRefer prioritizes the recovery of identity-consistent historical evidence, which is essential for fine-grained streaming video understanding.

\begin{table}[t]
\centering
\renewcommand{\arraystretch}{0.95}
\caption{Effect of streaming sampling rate on LiveRefer performance in LiveRefer-Bench MCQ tasks.
}
\vspace{-1.5mm}
\label{tab:ablation_hyper}
\small
\begin{tabularx}{0.65\linewidth}{lc *{4}{Y}}
\toprule
Method & Input FPS & BT & RP & FR & Avg. \\
\midrule
Baseline-3B
& 1   & 46.65 & 60.78 & 63.53 & 56.55 \\
\hline
\multirow{4}{*}{\textbf{LiveRefer-3B}}
& 0.5 & 59.02 & 68.21 & 68.84 & 65.24 \\
& 1   & 60.10 & 68.94 & 69.65 & 66.10 \\
& 2   & 60.48 & 69.12 & 70.03 & 66.39 \\
& 4   & \textbf{60.90} & \textbf{69.55} & \textbf{70.46} & \textbf{66.81} \\
\midrule
Baseline-7B
& 1   & 52.04 & 63.39 & 66.35 & 60.13 \\
\hline
\multirow{4}{*}{\textbf{LiveRefer-7B}}
& 0.5 & 63.92 & 71.11 & 71.93 & 68.85 \\
& 1   & 64.93 & 71.45 & 72.19 & 69.40 \\
& 2   & 65.58 & 71.94 & 72.32 & 69.87 \\
& 4   & \textbf{65.91} & \textbf{72.28} & \textbf{72.44} & \textbf{70.17} \\
\bottomrule
\end{tabularx}
\vspace{-3.0mm}
\end{table}

\begin{table}[t]
\centering
\caption{Effect of temporal context scope on MCQ performance in LiveRefer-Bench. Query Frame uses only the frame at the query timestamp, while Local Window leverages keyframes stored in DMB from the preceding 5-second window before the query frame. All variants use LiveRefer-3B.}
\vspace{-1.5mm}
\label{tab:scope-mcq}
\small
\begin{tabularx}{0.65\linewidth}{l *{4}{Y}}
\toprule
Setting       & BT    & RP    & FR    & Avg.  \\ \midrule
Query Frame    & 50.11 & 65.27 & 62.44 & 59.64 \\
Local Window & 54.21 & 66.32 & 64.78 & 61.96 \\
LiveRefer      & 60.10 & 68.94 & 69.65 & 66.10 \\ \bottomrule
\end{tabularx}
\vspace{-3.0mm}
\end{table}

\begin{table}[!t]
\centering
\caption{Effect of temporal context scope on the ON task in LiveRefer-Bench. Query Frame and Local Window follow the same configurations as in the MCQ comparison. All variants use LiveRefer-3B.}
\vspace{-1.5mm}
\label{tab:scope-narration}
\small
\begin{tabularx}{0.7\linewidth}{l *{6}{Y}}
\toprule
Setting       & TGA & TSC & ETC & SRF & NSC & Avg. \\
\midrule
Query Frame    & 3.41                    & 1.07                    & 1.02                    & 1.44                    & 1.32                    & 1.65                     \\
Local Window & 3.68                    & 1.92                    & 2.08                    & 2.21                    & 2.57                    & 2.49                     \\
LiveRefer      & 4.06                    & 3.08                    & 3.44                    & 2.88                    & 3.22                    & 3.34                     \\ \bottomrule
\end{tabularx}
\vspace{-4.0mm}
\end{table}

\noindent{\bf Sampling rate.}
Performance improves consistently from $0.5$ fps to $4$ fps, with BT showing the greatest sensitivity to temporal observation density (Table~\ref{tab:ablation_hyper}).
Even at $0.5$ fps, LiveRefer-3B and LiveRefer-7B exceed their corresponding $1$ fps baselines by $8.69$ percentage points and $8.72$ points, respectively.
Increasing the rate from $1$ fps to $4$ fps yields at most $0.77$ points additional improvement. We therefore use $1$ fps to balance evidence coverage and sampling efficiency.

\begin{figure*}[t]
\centering
\includegraphics[width=0.98\textwidth]{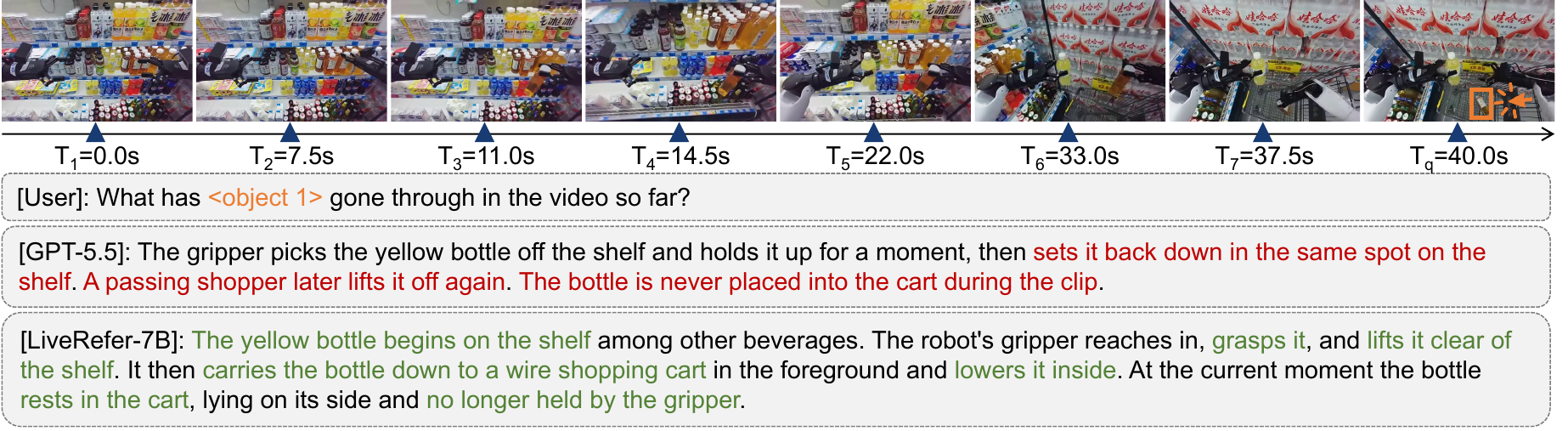}
\vspace{-1.5mm}
\caption{Qualitative success case of LiveRefer-7B on the Object Narration task in LiveRefer-Bench, complementing the example presented in the main paper. GPT-5.5~\cite{openai2025gpt55} is included for comparison. Red text highlights incorrect or unsupported content, while green text indicates correctly recovered object-centric events and trajectories.}
\vspace{-1.0mm}
\label{fig:qualitative_on_positive}
\end{figure*}

\begin{figure*}[t]
\centering
\includegraphics[width=0.98\textwidth]{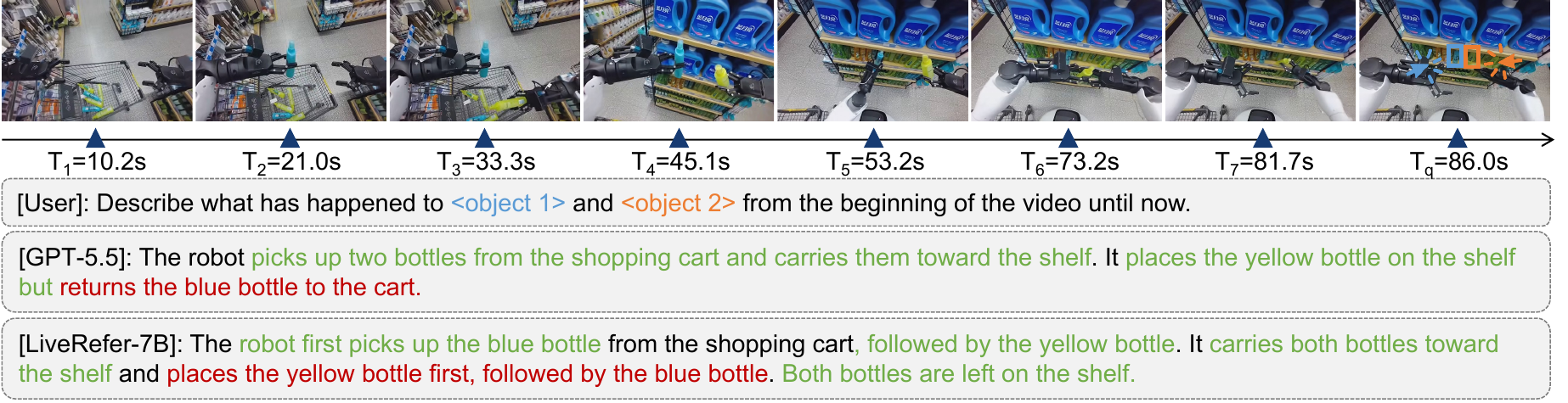}
\vspace{-1.5mm}
\caption{Qualitative failure case of LiveRefer-7B on the Object Narration task in LiveRefer-Bench, illustrating limitations in fine-grained temporal event ordering. GPT-5.5~\cite{openai2025gpt55} is included for comparison. Red text highlights incorrect or unsupported content, while green text indicates correctly recovered object-centric events and trajectories.}
\vspace{-3.0mm}
\label{fig:qualitative_on_negative}
\end{figure*}

\noindent{\bf Temporal context scope.}
To assess the role of temporal context in OC-SVU, we compare three settings with different levels of access to historical observations: Query Frame, Local Window, and LiveRefer. As shown in~Table~\ref{tab:scope-mcq} and~Table~\ref{tab:scope-narration}, the average MCQ accuracy increases from 59.64\% to 61.96\% and 66.10\%, while the average ON score improves from 1.65 to 2.49 and 3.34, respectively. Query Frame demonstrates substandard performance on BT, exhibiting a 16.62\% decrease compared to LiveRefer. For ON, it achieves a TGA score of 3.41 but scores only 1.07 on TSC and 1.02 on ETC, indicating that information from the query frame alone is insufficient to recover historical events and their temporal structure. Although Local Window improves both MCQ and ON performance over Query Frame, LiveRefer yields further absolute gains of 4.14 percentage points and 0.85 points, respectively, with particularly notable improvements on BT and ETC. These results highlight the importance of retaining and recovering historical evidence beyond recent observations for OC-SVU.

\subsection{Further Qualitative Analysis}

\begin{figure}[t]
\centering
\includegraphics[width=0.8\linewidth]{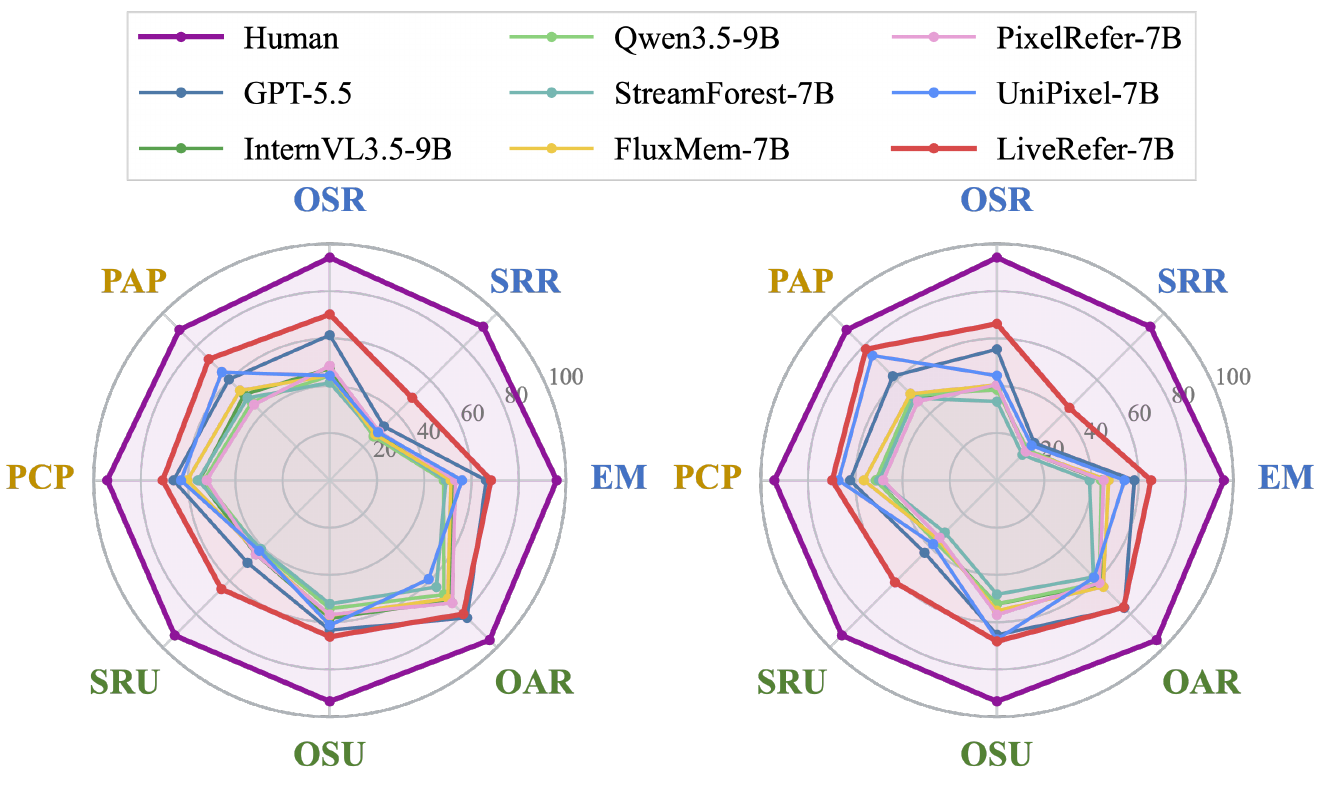}
\vspace{-1.0mm}
\caption{Task-wise performance comparison of representative MLLMs on MCQ in LiveRefer-Bench under exocentric (left) and egocentric (right) videos.}
\vspace{-4.0mm}
\label{fig:task_profiles}
\end{figure}

\noindent{\bf Cross-perspective comparison.}
As shown in Figure~\ref{fig:task_profiles}, LiveRefer-7B achieves the best MCQ performance among the evaluated models on both exocentric and egocentric videos, with consistent advantages across BT, RP, and FR.
The gains are particularly pronounced on SRR and SRU, highlighting the benefits of historical instance association and target-specific evidence recovery for spatial relation reasoning.
Nevertheless, substantial gaps to human performance remain on SRR and EM, indicating that accurately reconstructing historical spatial relations and complex object interactions remains challenging.

\begin{table}[t]
\centering
\caption{Performance on VideoRefer-Bench$^Q$ for object-centric video question answering. BQ, SQ, RIQ, RsQ, and FP denote Basic Questions, Sequential Questions, Relationship Questions, Reasoning Questions, and Future Predictions, respectively.}
\vspace{-1.5mm}
\label{tab:videorefer_qa}
\small
\begin{tabularx}{0.8\linewidth}{l *{6}{Y}}
\toprule
Method & BQ & SQ & RIQ & RsQ & FP & Avg. \\
\hline
LongVA-7B~\cite{zhang2024long}                 & 56.2 & 62.5 & 52.0 & 83.9 & 65.8 & 61.8 \\
LongVU-7B~\cite{shen2024longvu}                & 47.2 & 61.3 & 57.5 & 85.3 & 65.8 & 61.0 \\
LLaVA-OneVision-7B~\cite{li2024llava}          & 58.7 & 62.9 & 64.7 & 87.4 & 76.3 & 67.4 \\
Osprey-7B~\cite{yuan2024osprey}                & 45.9 & 47.1 & 30.0 & 48.6 & 23.7 & 39.9 \\
VideoRefer-7B~\cite{yuan2025videorefer}        & \underline{75.4} & 68.6 & 59.3 & \underline{89.4} & 78.1 & 71.9 \\
PixelRefer-7B~\cite{yuan2025pixelrefer}        & \textbf{84.5} & \textbf{76.9} & \textbf{71.5} & \textbf{89.5} & 79.7 & \textbf{79.4} \\
UniPixel-3B~\cite{liu2025unipixel}         & 73.6 & 70.3 & 60.7 & 88.8 & 78.0 & 72.2 \\
UniPixel-7B~\cite{liu2025unipixel}         & 68.9 & 73.1 & 64.7 & 88.8 & \underline{83.3} & 73.4 \\
\hline
\rowcolor{blue!5} \textbf{LiveRefer-3B} & 75.1 & 71.0 & 62.0 & 89.0 & 78.6 & 73.0 \\
\rowcolor{blue!5} \textbf{LiveRefer-7B} & 70.4 & \underline{74.0} & \underline{65.8} & 89.1 & \textbf{84.0} & \underline{74.1} \\
\thickhline
\end{tabularx}
\vspace{-2.0mm}
\end{table}

\begin{table}[t]
\centering
\vspace{-1.5mm}
\caption{Performance on VideoRefer-Bench$^D$ for object-centric video description. SC, AD, TD, and HD denote Subject Correspondence, Appearance Description, Temporal Description, and Hallucination Detection, respectively.}
\vspace{-1.5mm}
\label{tab:videorefer_desc}
\small
\begin{tabularx}{0.8\linewidth}{l *{5}{Y}}
\toprule
Method & SC & AD & TD & HD & Avg. \\
\hline
LongVA-7B~\cite{zhang2024long}                 & 2.63 & 1.59 & 2.12 & 2.10 & 2.11 \\
LongVU-7B~\cite{shen2024longvu}                & 2.02 & 1.45 & 1.98 & 1.12 & 1.64 \\
LLaVA-OneVision-7B~\cite{li2024llava}          & 2.62 & 1.58 & 2.19 & 2.07 & 2.12 \\
DAM-8B~\cite{lian2025dam}                      & \underline{4.69} & \textbf{3.61} & \underline{3.34} & 3.09 & \underline{3.68} \\
PAM-3B~\cite{lin2025pam}                       & 3.92 & 2.84 & 2.88 & 2.94 & 3.14 \\
VideoRefer-7B~\cite{yuan2025videorefer}        & 4.44 & 3.27 & 3.10 & 3.04 & 3.46 \\
PixelRefer-7B~\cite{yuan2025pixelrefer}        & \textbf{4.70} & \underline{3.59} & \textbf{3.39} & 3.13 & \textbf{3.70} \\
UniPixel-3B~\cite{liu2025unipixel}         & 4.04 & 3.15 & 3.10 & 3.37 & 3.42 \\
UniPixel-7B~\cite{liu2025unipixel}         & 3.83 & 3.07 & 2.96 & \underline{3.62} & 3.37 \\
\hline
\rowcolor{blue!5} \textbf{LiveRefer-3B} & 4.16 & 3.23 & 3.18 & 3.44 & 3.50 \\
\rowcolor{blue!5} \textbf{LiveRefer-7B} & 3.95 & 3.15 & 3.05 & \textbf{3.68} & 3.46 \\
\thickhline
\end{tabularx}
\vspace{-2mm}
\end{table}

\noindent{\bf Narration examples.}
Figure~\ref{fig:qualitative_on_positive} and Figure~\ref{fig:qualitative_on_negative} present complementary success and failure cases of the ON task, illustrating the capabilities and limitations of LiveRefer in recovering object-centric events.
In the success case (Figure~\ref{fig:qualitative_on_positive}), LiveRefer-7B correctly associates the prompted bottle with earlier observations and recovers its transfer from the shelf to the cart, whereas GPT-5.5~\cite{openai2025gpt55} misses this event.
In the failure case (Figure~\ref{fig:qualitative_on_negative}), LiveRefer-7B correctly identifies the main manipulation events involving the two bottles but incorrectly describes their temporal order.
This error illustrates the remaining challenges in accurately reconstructing the sequence of closely related object interactions.

\subsection{Object-Centric Offline Video Understanding}
To further assess the applicability of LiveRefer to object-centric offline video understanding, we evaluate LiveRefer on VideoRefer-Bench~\cite{yuan2025videorefer} and EOC-Bench~\cite{yuan2025eocbench} following their original protocols and metrics.

\noindent{\bf VideoRefer-Bench.}
On VideoRefer-Bench$^{Q}$, LiveRefer-3B and LiveRefer-7B improve their UniPixel baselines across all five question types, with average gains of $0.8$ points and $0.7$ points (Table~\ref{tab:videorefer_qa}).
LiveRefer-7B further achieves the highest Future Predictions (FP) accuracy of $84.0\%$, exceeding PixelRefer-7B~\cite{yuan2025pixelrefer} by $4.3$ points.
On VideoRefer-Bench$^{D}$, both variants improve their corresponding baselines across all four dimensions (Table~\ref{tab:videorefer_desc}).
The consistent Subject Correspondence (SC) gains indicate more reliable alignment with the specified objects, while LiveRefer-7B achieves the highest Hallucination Detection (HD) score of $3.68$, indicating fewer unsupported facts and actions in the generated descriptions.
These gains demonstrate LiveRefer's applicability to offline object-centric video understanding.

\noindent{\bf EOC-Bench.}
On EOC-Bench, LiveRefer-3B and LiveRefer-7B outperform the corresponding baselines by $13.09$ points and $10.68$ points, respectively, with gains across all three temporal categories (Table~\ref{tab:eoc_qa}).
Both variants exhibit particularly pronounced improvements in Object State Retrospection (OSR) and Object Location Retrospection (OLR), reflecting more effective recovery of historical object states and locations.
LiveRefer-7B also achieves the highest overall accuracy of $47.21\%$ among the compared models and leads on Single-Choice Answer (SCA) and Open-Ended Questions (OQ) question types.
These results further demonstrate the effectiveness of LiveRefer across diverse temporal reasoning tasks and question formats (Table~\ref{tab:eoc_oe}).

\begin{sidewaystable}[p]
\centering
\caption{Performance across three temporal dimensions on EOC-Bench. For Past, OSR, OLR, ORE, and ATP denote Object State Retrospection, Object Location Retrospection, Object Relationship Evolution, and Absolute Time Perception, respectively. For Present, ISR, OR, PFI, and AP denote Immediate State Recognition, Object Relationship, Purpose and Function Inference, and Anomaly Perception, respectively. For Future, TMP, SCP, and DRP denote Trajectory and Motion Prediction, State Change Prediction, and Dynamic Relationship Prediction, respectively. The best and second-best results are bolded and underlined, respectively.}
\vspace{-1.5mm}
\label{tab:eoc_qa}
\small
\begin{tabularx}{\linewidth}{l c *{15}{Y}}
\thickhline
\multirow{2}{*}{Method} & \multirow{2}{*}{Input} & \multirow{2}{*}{Avg.}
& \multicolumn{5}{c}{Past}
& \multicolumn{5}{c}{Present}
& \multicolumn{4}{c}{Future} \\
\cmidrule(lr){4-8}\cmidrule(lr){9-13}\cmidrule(lr){14-17}
& & & OSR & OLR & ORE & ATP & Avg.
    & ISR & OR & PFI & AP & Avg.
    & TMP & SCP & DRP & Avg. \\
\hline
LongVA-7B~\cite{zhang2024long} & 32f & 35.34 & 36.84 & 43.36 & 17.83 & 15.32 & 28.69 & 38.19 & 36.58 & 48.06 & 42.16 & 40.36 & 39.02 & \underline{42.06} & 40.91 & 40.63 \\
LLaVA-OneVision-7B~\cite{li2024llava} & 32f & 40.46 & 40.72 & 45.53 & 22.84 & 9.53 & 30.15 & 54.10 & 43.07 & 52.58 & \underline{46.08} & 50.37 & \underline{47.32} & 37.38 & 46.59 & 43.00 \\
VideoLLaMA3-7B~\cite{zhang2025videollama} & 1fps & \underline{46.04} & 45.15 & 52.85 & 24.51 & \underline{15.54} & 35.00 & \textbf{57.96} & \textbf{48.67} & \textbf{62.58} & \textbf{49.02} & \textbf{56.01} & \textbf{52.20} & \textbf{49.54} & \textbf{48.86} & \textbf{50.49} \\
Osprey-7B~\cite{yuan2024osprey} & 1f & 27.36 & 22.71 & 20.33 & 15.88 & 7.41 & 16.78 & 42.88 & 29.50 & 32.58 & 29.41 & 36.13 & 39.51 & 30.37 & 28.41 & 33.73 \\
VideoRefer-7B~\cite{yuan2025videorefer} & 16f & 40.44 & 47.37 & 55.01 & 23.40 & 10.59 & 34.69 & 48.91 & 39.82 & 53.55 & 38.24 & 46.88 & 41.95 & 35.51 & 43.18 & 39.45 \\
UniPixel-3B~\cite{liu2025unipixel} & 16f & 32.83 & 35.18 & 40.11 & 22.84 & 10.21 & 27.50 & 42.71 & 32.15 & 33.55 & 28.43 & 36.87 & 42.93 & 31.78 & 36.36 & 37.08 \\
UniPixel-7B~\cite{liu2025unipixel} & 16f & 36.53 & 37.95 & 42.55 & 24.23 & 7.51 & 28.55 & 46.40 & 38.35 & 44.19 & 34.31 & 42.95 & 42.93 & 38.79 & 46.59 & 41.81 \\
\hline
\rowcolor{blue!5} \textbf{LiveRefer-3B} & 1fps & 45.92 & \underline{55.12} & \underline{60.43} & \underline{30.64} & 14.94 & \underline{40.91} & 55.11 & 44.84 & 58.39 & 42.16 & 52.30 & 45.37 & 39.25 & 46.59 & 43.00 \\
\rowcolor{blue!5} \textbf{LiveRefer-7B} & 1fps & \textbf{47.21} & \textbf{56.51} & \textbf{61.79} & \textbf{32.03} & \textbf{15.62} & \textbf{42.12} & \underline{56.95} & \underline{46.31} & \underline{59.03} & 43.14 & \underline{53.71} & 46.83 & 40.19 & \underline{47.73} & \underline{44.18} \\
\thickhline
\end{tabularx}
\end{sidewaystable}

\begin{sidewaystable}[p]
\centering
\caption{Performance across different QA types on EOC-Bench. SCA, MCA, TF, and OQ denote Single-Choice Answer, Multiple-Choice Answer, True/False, and Open-Ended Questions, respectively. The best and second-best results are bolded and underlined, respectively.}
\vspace{-1.5mm}
\label{tab:eoc_oe}
\small
\begin{tabularx}{\linewidth}{l c *{14}{Y}}
\toprule
\multirow{2}{*}{Method} & \multirow{2}{*}{Input}
& \multicolumn{4}{c}{Avg.}
& \multicolumn{4}{c}{Past}
& \multicolumn{3}{c}{Present}
& \multicolumn{3}{c}{Future} \\
\cmidrule(lr){3-6}\cmidrule(lr){7-10}\cmidrule(lr){11-13}\cmidrule(lr){14-16}
& & SCA & MCA & TF & OQ & SCA & MCA & TF & OQ & SCA & MCA & TF & SCA & MCA & TF \\
\hline
LongVA-7B~\cite{zhang2024long} & 32f & 41.73 & \underline{16.40} & 54.24 & 15.32 & 41.24 & 9.06 & \underline{44.44} & 15.32 & 41.97 & \underline{23.71} & \underline{61.43} & 42.11 & \textbf{24.42} & 50.00 \\
LLaVA-OneVision-7B~\cite{li2024llava} & 32f & 54.18 & 0.00 & \textbf{57.63} & 9.53 & 49.43 & 0.00 & \textbf{55.56} & 9.53 & 58.67 & 0.00 & \underline{61.43} & 50.77 & 0.00 & \textbf{55.10} \\
VideoLLaMA3-7B~\cite{zhang2025videollama} & 1fps & 57.15 & \textbf{17.27} & \underline{55.00} & \underline{15.54} & 52.33 & \underline{9.41} & \underline{44.44} & \underline{15.54} & \textbf{60.89} & \textbf{26.29} & \textbf{62.86} & \textbf{56.46} & \underline{24.00} & \underline{50.50} \\
VideoRefer-7B~\cite{yuan2025videorefer} & 16f & 54.27 & 0.00 & 54.24 & 10.59 & 57.12 & 0.00 & \textbf{55.56} & 10.59 & 54.43 & 0.00 & 60.00 & 46.75 & 0.00 & 50.00 \\
UniPixel-3B~\cite{liu2025unipixel} & 16f & 43.09 & 1.41 & 48.02 & 10.21 & 44.51 & 0.70 & 22.22 & 10.21 & 41.79 & 2.06 & 55.71 & 43.96 & 2.33 & 44.90 \\
UniPixel-7B~\cite{liu2025unipixel} & 16f & 46.73 & 8.47 & 54.24 & 7.51 & 45.90 & 4.18 & \textbf{55.56} & 7.51 & 46.68 & 15.46 & \underline{61.43} & 48.92 & 6.98 & 48.98 \\
\hline
\rowcolor{blue!5} \textbf{LiveRefer-3B} & 1fps & \underline{59.50} & 8.64 & 54.80 & 14.94 & \underline{63.18} & 9.06 & \textbf{55.56} & 14.94 & 59.41 & 9.28 & \underline{61.43} & 50.77 & 5.81 & 50.00 \\
\rowcolor{blue!5} \textbf{LiveRefer-7B} & 1fps & \textbf{60.86} & 10.41 & 54.80 & \textbf{15.62} & \textbf{64.44} & \textbf{10.80} & \textbf{55.56} & \textbf{15.62} & \underline{60.79} & 11.34 & \underline{61.43} & \underline{52.32} & 6.98 & 50.00 \\
\thickhline
\end{tabularx}
\end{sidewaystable}

\end{document}